\documentclass{article} % For LaTeX2e
\usepackage{iclr2027_conference,times}

\usepackage{amsmath,amsfonts,bm}

\def\eqref#1{equation~\ref{#1}}
\def\1{\bm{1}}

\DeclareMathAlphabet{\mathsfit}{\encodingdefault}{\sfdefault}{m}{sl}
\SetMathAlphabet{\mathsfit}{bold}{\encodingdefault}{\sfdefault}{bx}{n}

\usepackage{hyperref}
\usepackage{url}
\usepackage{todonotes}
\usepackage{booktabs}
\usepackage{wrapfig}
\usepackage{pifont}

\usepackage[table]{xcolor}
\usepackage{colortbl}

\definecolor{rankblue}{RGB}{107, 153, 242}
\newcommand{\bestcell}[1]{\cellcolor{rankblue!50}#1}
\newcommand{\secondcell}[1]{\cellcolor{rankblue!20}#1}

\newcommand{\besttext}[1]{\colorbox{rankblue!50}{#1}}
\newcommand{\secondtext}[1]{\colorbox{rankblue!20}{#1}}

\definecolor{bestblue}{RGB}{185, 215, 250}
\definecolor{secondblue}{RGB}{224, 238, 255}

\title{SampleSplat: Efficient Feed-Forward 3D Gaussian Splatting via Scene-Aware Spatial Sampling}

\author{%
\parbox[t]{\dimexpr\textwidth-2\tabcolsep\relax}{
\normalfont\small
\textbf{Ruishu Zhu}\textsuperscript{1,2}%
\quad
\textbf{Kai Jiang}\textsuperscript{1,2}
\quad
\textbf{Xiaozhen Qiao}\textsuperscript{2,3}
\quad
\textbf{Hongyuan Zhang}\textsuperscript{4}%
\thanks{Corresponding authors.\protect\newline\protect\hspace*{1.8em}Work done during an internship at TeleAI.}
\quad
\textbf{Xuelong Li}\textsuperscript{2}\footnotemark[2]
\\[8pt]
\parbox{\linewidth}{
\raggedright
\normalfont\footnotesize
\textsuperscript{1}School of Artificial Intelligence, OPtics and ElectroNics (iOPEN),
Northwestern Polytechnical University\\
\textsuperscript{2}Institute of Artificial Intelligence, China Telecom (TeleAI)\\
\textsuperscript{3}School of Information Science and Technology,
University of Science and Technology of China\\
\textsuperscript{4}The University of Hong Kong
}
\\[5pt]
\normalfont\footnotesize
\texttt{hyzhang98@gmail.com, xuelong\_li@ieee.org}
}
}

\iclrfinalcopy
\begin{document}

\setcounter{footnote}{1}% Use the dagger for corresponding authors.
\maketitle
\pagestyle{plain}
\thispagestyle{plain}

\begin{abstract}
Feed-forward 3D Gaussian Splatting enables rapid scene reconstruction, but pixel-aligned Gaussian allocation couples representation capacity to input resolution and view count, preventing adaptive allocation of the Gaussian budget according to scene complexity.
To address this limitation, we present \textbf{SampleSplat}, a feed-forward framework that decouples Gaussian generation from the input pixel grid through \textbf{scene-aware probabilistic sampling}. Given 3D anchors constructed from image features and estimated geometry, our sampling module jointly learns anchor selection and spatial offsets, enabling Gaussians to be adaptively allocated and positioned under a shared budget. The module is trained end-to-end using only reconstruction supervision, without handcrafted complexity measures or auxiliary allocation labels.
As a result, SampleSplat supports \textbf{variable-view inputs, including monocular input}, and \textbf{flexible input resolutions within a single model}, while enabling \textbf{adaptive allocation} under a controllable Gaussian budget.
Experiments on DL3DV-10K demonstrate state-of-the-art novel view synthesis performance across these settings, with monocular reconstruction taking $90.97$~ms at the native resolution of $540\times960$. 
\end{abstract}

\begin{figure}[!h]
    \centering
    \vspace{-10pt}
    \includegraphics[width=\linewidth]{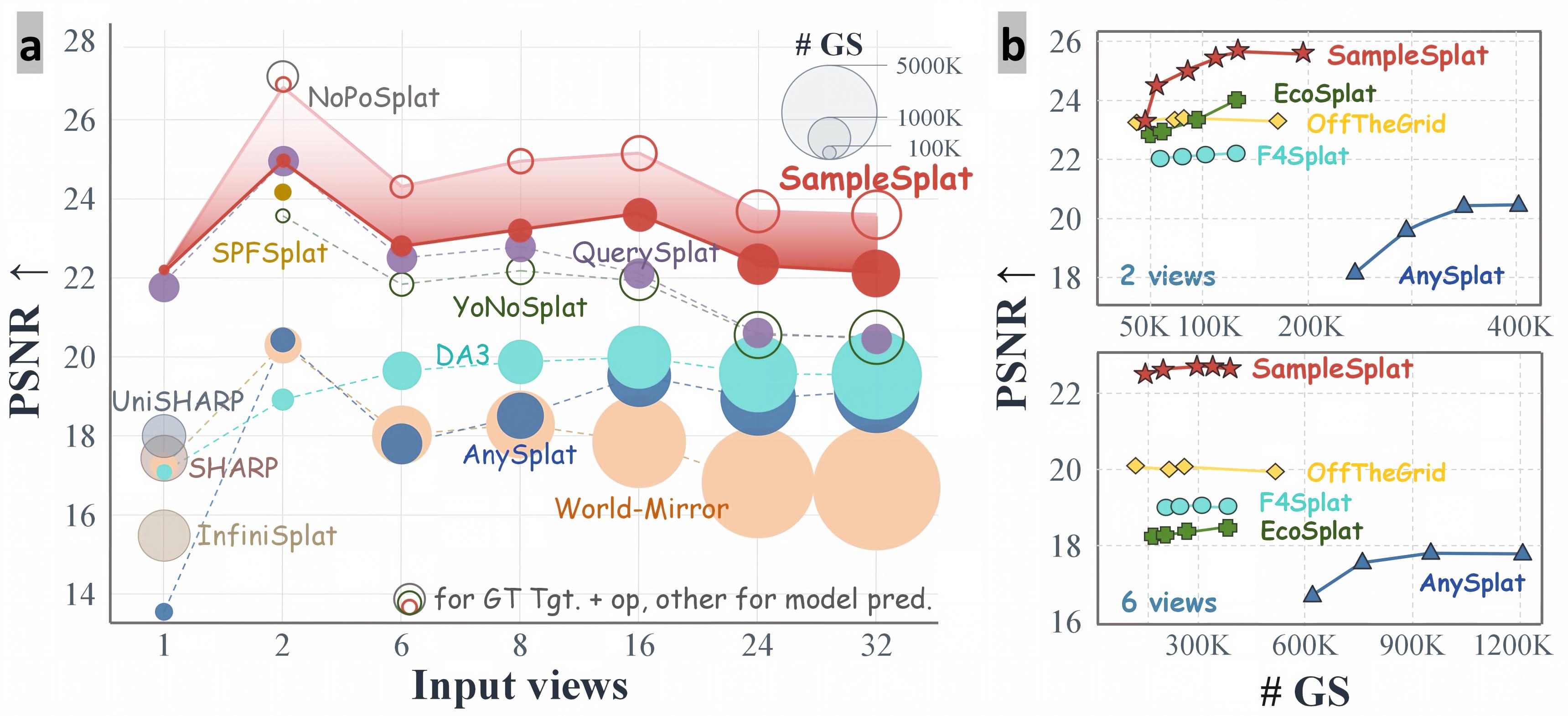}
    \caption{\textbf{(a) Performance and Gaussian efficiency under variable-view inputs. (b) Rendering quality vs.\ \#GS.} SampleSplat maintains high rendering quality while using fewer Gaussians across both settings.}
    \label{fig:comp_gs}
    \vspace{-10pt}
\end{figure}

\section{Introduction}

Rapidly reconstructing renderable 3D scenes from one or multiple images is essential for novel view synthesis and 3D content creation, and a wide range of downstream visual intelligence
applications~\citep{shi2026intelligent}.
3D Gaussian Splatting (3DGS) achieves high-quality real-time rendering through explicit scene representation and efficient rasterization~\citep{kerbl2023gaussians}, but its iterative per-scene optimization incurs substantial reconstruction costs.
Feed-forward methods~\citep{charatan2024pixelsplat,chen2024mvsplat,xu2025depthsplat} learn to map images directly to Gaussian representations in a single forward pass, enabling efficient scene reconstruction. NoPoSplat~\citep{ye2025noposplat} and SPFSplat~\citep{spfsplat} further reduce the reliance on known input camera poses. AnySplat~\citep{jiang2025anysplat} and YoNoSplat~\citep{ye2026yonosplat} enable scene reconstruction from uncalibrated images, extending its applicability to casual capture settings.

Many feed-forward methods generate Gaussians by assigning a predefined number of primitives to each pixel or local image region~\citep{charatan2024pixelsplat,chen2024mvsplat,ye2025noposplat,singhal2026adaptivesplat}.
This design provides direct geometric initialization but rigidly ties representation capacity to input resolution and the number of views.
When the number, resolution, and aspect ratio of input images vary, many existing methods cannot accommodate these configurations within a single model, limiting their applicability across capture settings~\citep{ye2025noposplat,sharp,jiang2025anysplat,ye2026yonosplat}.
Moreover, \textbf{the number of Gaussians needed is not necessarily proportional to the input pixel count}: flat regions and complex boundaries have different modeling requirements, while uniform sampling across overlapping views can introduce artifacts when their estimated poses are imperfect. Therefore, increasing Gaussian counts in proportion to input size can lead to \textbf{inefficient budget use, high computational costs, and additional noise}.

\begin{figure}[!t]
    \centering
    \includegraphics[width=\linewidth]{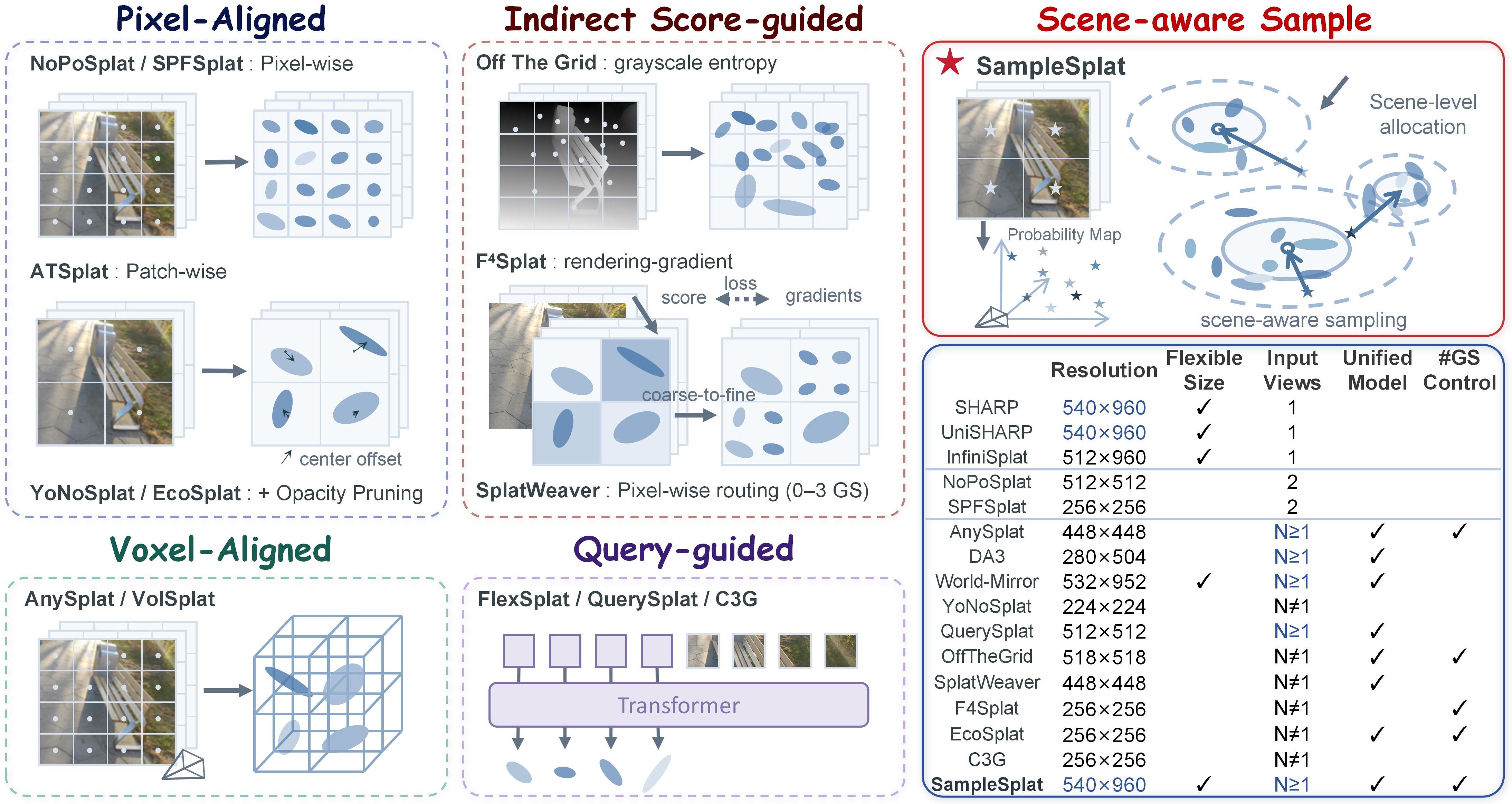}
    \caption{\textbf{Overview of existing strategies for flexible Gaussian organization.} The comparison of model capabilities and settings highlights SampleSplat as the most flexible framework, supporting flexible input sizes, variable-view inputs, unified modeling, and explicit Gaussian-budget control.}
    \label{fig:exist_method}
    \vspace{4pt}
\end{figure}

As shown in Figure~\ref{fig:exist_method}, prior works explore more flexible Gaussian organization beyond pixel grids. AnySplat~\citep{jiang2025anysplat} aggregates per-pixel predictions through differentiable voxelization, while QuerySplat~\citep{li2026querysplat} generates Gaussians with learnable queries. Beyond spatial flexibility, recent methods also adapt Gaussian density to local reconstruction complexity. Off The Grid~\citep{moreau2026off} uses patch-level grayscale entropy to assign density levels, whereas F4Splat~\citep{kim2026f4splat} and ATSplat~\citep{cho2026atsplat} learn densification and uncertainty scores supervised by rendering gradients and reconstruction errors, respectively.
From the perspective of task entropy and Positive-Incentive Noise~\citep{li2022positive,VPN,an2026ai,shao2025ai}, different regions may contribute unequally to the uncertainty and difficulty of the reconstruction task, suggesting that model capacity should be adaptively allocated according to their reconstruction demands.
These methods demonstrate the value of allocating more capacity to challenging regions, but rely on handcrafted complexity measures or explicitly constructed auxiliary scoring targets. Therefore, it is worth exploring how to \textbf{learn regional Gaussian allocation directly through reconstruction supervision}, using scene features to distribute a prescribed budget according to local modeling needs.

Accordingly, we propose \textbf{SampleSplat}, a feed-forward framework that reconstructs 3D Gaussian scenes from one or multiple uncalibrated images through scene-aware spatial sampling. As shown in Figure~\ref{fig:pipeline}, we construct 3D anchors using geometric features and camera estimates from DA3~\citep{lin2025depth}, together with local appearance and learned GS depth, to support scene-aware Gaussian sampling.
The core of SampleSplat is a \textbf{scene-aware probabilistic sampling} module that jointly learns how to allocate and position Gaussians under a shared budget. The model predicts selection probabilities across anchors and offset means and standard deviations for each anchor, then samples Gaussian centers and decodes their attributes. Trained solely through reconstruction supervision, the module requires no explicit complexity labels.

On DL3DV-10K~\citep{ling2024dl3dv}, SampleSplat achieves state-of-the-art performance across monocular, sparse-view, and dense-view settings. As shown in Figure~\ref{fig:comp_gs}, it attains high rendering quality with substantially fewer Gaussians while supporting flexible control over the Gaussian budget. For monocular reconstruction at $540\times960$ resolution, SampleSplat requires only \textbf{90.97~ms}, with learned sampling adaptively allocating more Gaussians to object boundaries and regions with complex textures.
Our main contributions are as follows:

\begin{itemize}
    \item 
    We propose SampleSplat, \textbf{a unified feed-forward framework} for uncalibrated 3D scene reconstruction. One model supports variable-view inputs, including monocular input, accommodates flexible image sizes and allows explicit control over the Gaussian budget.

    \item 
    We design an anchor selection and conditional spatial sampling module that jointly allocates and positions Gaussians according to local reconstruction demands under a controllable budget. By fully utilizing the representational capacity of each Gaussian, the module enables \textbf{fast}, \textbf{high-fidelity} reconstruction with \textbf{far fewer Gaussians} than existing approaches.

    \item 
    We achieve \textbf{state-of-the-art} performance on multiple metrics in monocular, sparse-view, and dense-view settings on DL3DV-10K, reaching \textbf{25.09~dB} with only two input views. At $540\times960$ resolution, monocular reconstruction takes \textbf{only 90.97~ms}.
\end{itemize}
\section{Related Work}

\subsection{Feed-Forward 3D Gaussian Splatting}
3D Gaussian Splatting (3DGS)~\citep{kerbl2023gaussians} enables high-quality, real-time novel view synthesis but requires time-consuming per-scene optimization. Feed-forward methods accelerate reconstruction by predicting Gaussian parameters from images. While pixelSplat, MVSplat, and DepthSplat~\citep{charatan2024pixelsplat,chen2024mvsplat,xu2025depthsplat} rely on known camera parameters, NoPoSplat~\citep{ye2025noposplat} removes the need for input camera poses, and AnySplat and YoNoSplat~\citep{jiang2025anysplat,ye2026yonosplat} support uncalibrated images.
However, two limitations remain. First, methods such as pixelSplat and MVSplat employ fixed per-pixel Gaussian allocation~\citep{charatan2024pixelsplat,chen2024mvsplat}, coupling representation size to image resolution and view count. This allocation does not adapt to`' scene complexity or cross-view redundancy, limiting representation efficiency and scalability.
Second, existing methods exhibit limitations in input flexibility and resolution, such as supporting only specific view counts~\citep{ye2025noposplat,spfsplat,sharp}, lacking single-image reconstruction capabilities~\citep{ye2026yonosplat,ye2025noposplat}, or being restricted to fixed low resolutions and aspect ratios~\citep{jiang2025anysplat,ye2026yonosplat,li2026querysplat}. These constraints limit their applicability to diverse input settings.

\subsection{3D Foundation Models}
Through large-scale pretraining, 3D visual foundation models learn transferable geometric priors for spatial perception and scene reconstruction~\citep{xu2026representation,zhu2026viewmask}. DUSt3R~\citep{wang2024dust3r} simplifies 3D reconstruction by directly regressing point maps from uncalibrated image pairs, while MASt3R~\citep{mast3r} improves image matching by combining geometric prediction with local feature learning. Subsequent models, including VGGT~\citep{wang2025vggt}, Pi3~\citep{wang2026pi}, and DA3~\citep{lin2025depth}, extend this direction towards more general feed-forward multi-view geometry prediction, recovering depth, camera parameters, and scene structure.
These geometric priors also support downstream reconstruction and novel view synthesis. However, translating them into compact, high-quality Gaussian representations while accommodating varying numbers of input views and flexible input resolutions remains an important research question. Our work explores the integration of 3D foundation models with adaptive Gaussian reconstruction towards this goal.
\section{SampleSplat Framework}

\begin{figure}[!t]
    \centering
    \includegraphics[width=\linewidth]{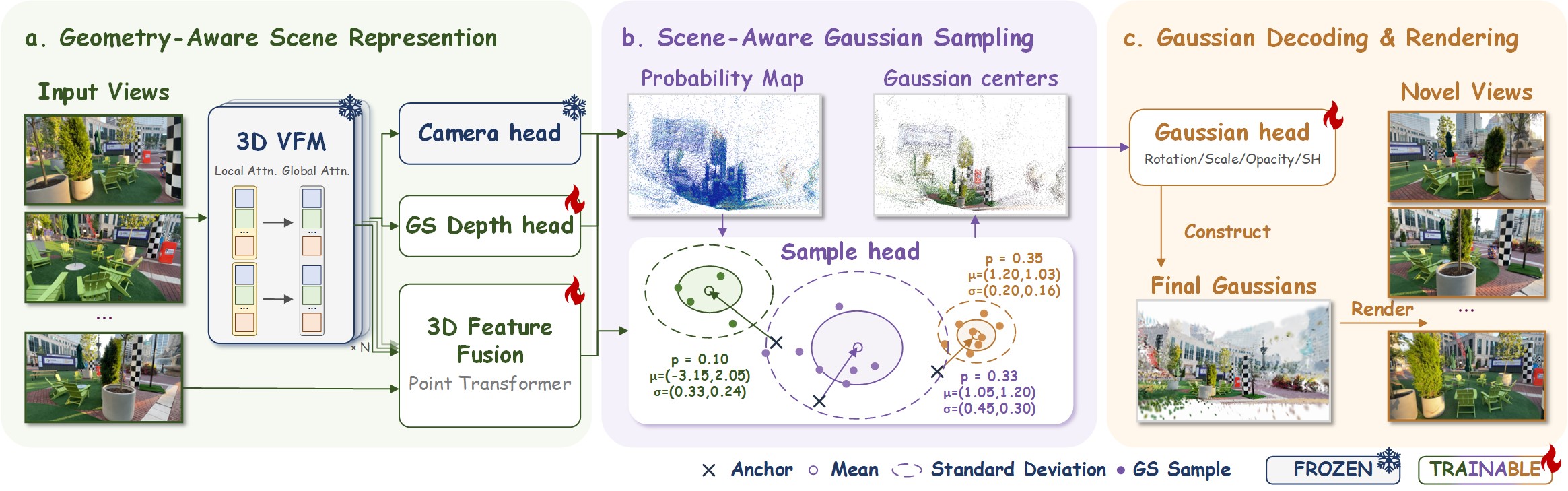}
    \caption{\textbf{Overview of SampleSplat.} (a) Geometry-Aware Scene Representation: Geometric features from a 3D VFM are fused with local appearance features to form a unified scene representation. (b) Scene-Aware Gaussian Sampling: Sampling probabilities, offset means, and standard deviations are predicted to adaptively sample Gaussian centers. (c) Gaussian Decoding and Rendering: Gaussian attributes are decoded to construct a 3D Gaussian representation for novel-view rendering.}
    \label{fig:pipeline}
\end{figure}

To enable flexible and adaptive 3D reconstruction from uncalibrated images, we propose \textbf{SampleSplat}, a unified feed-forward framework that learns geometry-aware scene representations together with scene-aware probabilistic sampling.
Given variable-view inputs, including monocular input, SampleSplat accommodates flexible image sizes and produces high-fidelity 3D Gaussian representations under an explicitly controllable Gaussian budget (Figure~\ref{fig:pipeline}).
Section~\ref{sec:geometry_representation} first constructs geometry-aware 3D anchors and scene features. Section~\ref{sec:gaussian_sampling} then uses them to allocate, sample, and decode Gaussians under a shared budget. Section~\ref{sec:model_training} finally explains how reconstruction supervision jointly trains the sampling distributions and Gaussian representation.

\subsection{Geometry-Aware Scene Representation}
\label{sec:geometry_representation}
\paragraph{Pretrained 3D VFM Features}
We adopt Depth Anything 3 (DA3)~\citep{lin2025depth} as our pretrained
visual geometry model. Its multi-view geometric priors and 3D spatial
representations support the reconstruction network in capturing
cross-view correspondences and scene structure.
During training, we freeze the DA3 geometry backbone and camera head while optimizing the feature adapters and GS depth head. Multi-level single-view and multi-view features preserve local image structure and cross-view geometric information, respectively, and are mapped to a shared spatial grid by the adapters. Initialized with pretrained depth-head weights, the GS depth head learns reconstruction-oriented depth $\widehat{D}_i$ and confidence $\widehat{C}_i$ through reconstruction supervision. These predictions provide geometric cues for local anchor positioning and aggregation and are combined with RGB inputs and adapted features for Gaussian prediction.

\paragraph{3D Feature Fusion}
Given $N$ input images $\mathcal{I}_{\mathrm{in}}=\{I_i\}_{i=1}^{N}$, we align DA3 and multi-scale CNN features to a shared $h\times w$ grid and fuse them with RGB, GS depth, and confidence to obtain anchor features $\mathbf{z}_j$.
This design is motivated by prior studies showing that self-attention and convolution capture complementary global/low-frequency and local/high-frequency information~\citep{park2022how,chen2023vision,peng2021conformer}, and follows the common practice in feed-forward Gaussian splatting of combining Transformer-based geometric features with CNN or RGB shortcuts to preserve fine-grained appearance details~\citep{ye2025noposplat,jiang2025anysplat,infinisplat}.
For each anchor, confidence-guided attention aggregates pixel coordinates and GS depth within its associated image region. The predicted cameras then map the aggregated coordinates and depth to its 3D position $\mathbf{a}_j$. A Point Transformer~\citep{zhao2021point,xu2026resplat} enriches the features with spatial and cross-view information across all $L=Nhw$ anchors:
\begin{equation}
\mathbf{f}_j = \mathbf{z}_j +
\operatorname{PT}\left(
\{(\mathbf{a}_k,\mathbf{z}_k)\}_{k=1}^{L}
\right)_j.
\label{eq:scene_feature_encoding}
\end{equation}
The resulting position--feature pairs guide subsequent scene-aware Gaussian sampling.

\subsection{Scene-Aware Gaussian Sampling}
\label{sec:gaussian_sampling}
To break the rigid coupling between Gaussian count and input pixels while avoiding redundant primitives across views, we propose scene-aware Gaussian sampling that jointly learns where to allocate Gaussians and how to place them in 3D under a unified, controllable budget shared across variable-view uncalibrated inputs.

\paragraph{Sampling Probability}
A probability head predicts a score $s_j=f_{\mathrm{prob}}(\mathbf{f}_j)$ for each anchor. We normalize scores across all $L$ anchors and mix the learned probabilities with a uniform component:
\begin{equation}
 p_j=(1-\eta)\frac{\exp(s_j)}{\sum_{k=1}^{L}\exp(s_k)}+\frac{\eta}{L}.
 \label{eq:scene_sampling_probability}
\end{equation}
Here, $\eta$ controls uniform mixing, preserving sampling opportunities for low-probability anchors. The probabilities are learned through reconstruction supervision without explicit complexity labels.

\paragraph{Spatial Sampling}
For each anchor, a geometry head predicts a normalized offset mean $\boldsymbol{\delta}_j$ and standard deviation $\boldsymbol{\sigma}_j$. Given $M=\operatorname{round}(\rho(N)L)$, where $\rho(N)$ is a view-dependent budget ratio, we select anchors with replacement and sample Gaussian centers through reparameterization:
\begin{equation}
\begin{aligned}
 z_k&\sim\operatorname{Categorical}(p_1,\ldots,p_L),\qquad
 \boldsymbol{\epsilon}_k\sim\mathcal{N}(\mathbf{0},\mathbf{I}),\\
 \mathbf{o}_k&=\boldsymbol{\delta}_{z_k}
       +\boldsymbol{\sigma}_{z_k}\odot\boldsymbol{\epsilon}_k,\\
 \boldsymbol{\mu}_k&=\mathbf{a}_{z_k}+\ell_{z_k}\mathbf{o}_k.
\end{aligned}
\label{eq:sampled_gaussian_center}
\end{equation}
Here, $z_k$ indexes the source anchor, and $\ell_j=|\overline{d}_j|/\sqrt{(f_{x,j}w)(f_{y,j}h)}$ converts normalized offsets to 3D displacements using the anchor depth $\overline{d}_j$ and normalized focal lengths $f_{x,j},f_{y,j}$ of its source view. The expected number of samples from anchor $j$ is $\mathbb{E}[n_j]=Mp_j$: sampling probabilities control allocation, while offset means and standard deviations control local position and dispersion.

Together, these steps define a scene-conditioned mixture distribution over Gaussian centers:
\begin{equation}
 p(\mathbf{x}\mid\mathcal{I}_{\mathrm{in}})=
 \sum_{j=1}^{L}p_j\,
 \mathcal{N}\!\left(\mathbf{x};
 \mathbf{a}_j+\ell_j\boldsymbol{\delta}_j,
 \ell_j^2\operatorname{diag}(\boldsymbol{\sigma}_j^2)\right).
 \label{eq:scene_spatial_distribution}
\end{equation}
This formulation allows SampleSplat to adapt both Gaussian allocation and spatial coverage to local reconstruction demands, using a controllable budget more efficiently. At inference time, SampleSplat can control the total number of sampled Gaussians by adjusting the budget ratio $\rho(N)$ independently of its training-time value or by setting the budget $M$ directly. As shown in Figure~\ref{fig:comp_gs}, SampleSplat achieves high rendering quality with substantially fewer Gaussians across different input-view settings, while allowing explicit control over the quality--efficiency trade-off.

\paragraph{Gaussian Decoding}
We inject each sampled offset into its source anchor feature through a lightweight residual encoder:
\begin{equation}
 \widetilde{\mathbf{f}}_k=\mathbf{f}_{z_k}+f_{\mathrm{offset}}(\mathbf{o}_k).
 \label{eq:offset_conditioned_feature}
\end{equation}
A shared Gaussian head decodes rotation, scale, opacity, and spherical harmonic coefficients from $\widetilde{\mathbf{f}}_k$, while centers are determined by sampling. The decoded Gaussians constitute the scene representation $\mathcal{G}$, from which novel views are synthesized via differentiable Gaussian rasterization.

\subsection{Model Training}
\label{sec:model_training}
Reconstruction supervision is applied directly to the feed-forward output to jointly learn Gaussian attributes and sampling distributions.

\paragraph{Distribution Learning}
Spatial offsets receive gradients through reparameterization. To train the probability head despite discrete source selection, we introduce an opacity-based gradient surrogate:
\begin{equation}
 g_k=\exp\!\left[\beta\left(\log p_{z_k}-\operatorname{sg}(\log p_{z_k})\right)\right],
 \qquad \widetilde{\alpha}_k=\alpha_k g_k,
 \label{eq:sampling_gradient_surrogate}
\end{equation}
where $\operatorname{sg}$ denotes stop-gradient. Since $g_k=1$ in the forward pass, rendering opacity is unchanged, while the backward pass provides a learning signal to the probability head. This is a biased gradient surrogate. We also detach $\ell_j$ in the offset branch, while preserving gradients through anchor positions and sampled offsets.

\paragraph{Loss Functions}
We supervise input-view reconstruction and target-view synthesis with a rendering loss $\mathcal{L}_{\mathrm{render}}$ combining pixel-wise L1 and perceptual terms, and regularize normalized inverse depth with an edge-aware smoothness loss $\mathcal{L}_{\mathrm{smooth}}$. The overall objective is
\begin{equation}
\begin{aligned}
 \mathcal{L}={}&\mathcal{L}_{\mathrm{render}}(\mathcal{S}_{\mathrm{in}})
 +\mathcal{L}_{\mathrm{render}}(\mathcal{S}_{\mathrm{tgt}})+\lambda_{\mathrm{smooth}}\mathcal{L}_{\mathrm{smooth}},
\end{aligned}
\label{eq:total_loss}
\end{equation}
where $\mathcal{S}_{\mathrm{in}}$ and $\mathcal{S}_{\mathrm{tgt}}$ denote the input and target view sets. Detailed loss definitions and weights are provided in Appendix~\ref{app:loss_details}.

\subsection{Optional Test-Time Pose Alignment}
\label{sec:test_time_pose_alignment}
To assess the effect of camera errors on view-synthesis evaluation, we optionally refine target poses after feed-forward reconstruction. All Gaussian attributes, network parameters, and camera intrinsics are fixed; only target rotations and translations are optimized. For a world-to-camera transform $E_v$, we apply the incremental update $E_v^{(t+1)}=\exp(\boldsymbol{\xi}_v^{\wedge})E_v^{(t)}$,
where $\boldsymbol{\xi}_v\in\mathfrak{se}(3)$. We minimize image MSE plus VGG-LPIPS weighted by $0.05$ for $100$ steps. This optional procedure requires target images and does not modify the reconstructed Gaussians. Results with and without alignment are reported separately.
\section{Experiments}

\begin{table*}[!t]
    \centering
    \vspace{-10pt}
    \setlength{\tabcolsep}{2.2pt}
    \caption{
    \textbf{Quantitative evaluation of sparse-view novel-view synthesis.}
    PSNR, SSIM, LPIPS, and DISTS are reported under different context-view settings.
    The \protect\besttext{best} and \protect\secondtext{second-best} results are highlighted
    for each metric and setting within each pose group.
    }
    \label{tab:sparse_view_nvs}
    \resizebox{\textwidth}{!}{%
    \begin{tabular}{l*{16}{c}}
    \toprule
    Method
    & \multicolumn{4}{c}{2 views}
    & \multicolumn{4}{c}{6 views}
    & \multicolumn{4}{c}{8 views}
    & \multicolumn{4}{c}{Avg.} \\
    \cmidrule(lr){2-5}
    \cmidrule(lr){6-9}
    \cmidrule(lr){10-13}
    \cmidrule(lr){14-17}
    & \textbf{PSNR} $\boldsymbol{\uparrow}$
    & \textbf{SSIM} $\boldsymbol{\uparrow}$
    & \textbf{LPIPS} $\boldsymbol{\downarrow}$
    & \textbf{DISTS} $\boldsymbol{\downarrow}$
    & \textbf{PSNR} $\boldsymbol{\uparrow}$
    & \textbf{SSIM} $\boldsymbol{\uparrow}$
    & \textbf{LPIPS} $\boldsymbol{\downarrow}$
    & \textbf{DISTS} $\boldsymbol{\downarrow}$
    & \textbf{PSNR} $\boldsymbol{\uparrow}$
    & \textbf{SSIM} $\boldsymbol{\uparrow}$
    & \textbf{LPIPS} $\boldsymbol{\downarrow}$
    & \textbf{DISTS} $\boldsymbol{\downarrow}$
    & \textbf{PSNR} $\boldsymbol{\uparrow}$
    & \textbf{SSIM} $\boldsymbol{\uparrow}$
    & \textbf{LPIPS} $\boldsymbol{\downarrow}$
    & \textbf{DISTS} $\boldsymbol{\downarrow}$ \\
    \midrule
    \multicolumn{17}{l}{\textit{Model-predicted Tgt. Pose}} \\
    \addlinespace[2pt]
    AnySplat
    & 20.4296 & 0.6081 & 0.2808 & 0.1179
    & 17.7976 & 0.5177 & 0.3742 & {0.1578}
    & 18.5095 & 0.5438 & 0.3581 & {0.1579}
    & 18.9122 & 0.5565 & 0.3377 & {0.1445} \\
    SPFSplat
    & 24.1690 & 0.7490 & {0.2800} & 0.1679
    & - & - & - & -
    & - & - & - & -
    & - & - & - & - \\
    World-Mirror
    & 20.2996 & 0.6039 & 0.2847 & \bestcell{0.0904}
    & 18.0239 & 0.5205 & 0.4222 & 0.1783
    & 18.2896 & 0.5331 & 0.4217 & 0.1863
    & 18.8710 & 0.5525 & 0.3762 & 0.1517 \\
    DA3
    & 18.9184 & 0.5645 & 0.4251 & 0.2072
    & 19.6471 & 0.5992 & 0.4013 & 0.2025
    & 19.8720 & 0.6045 & 0.3914 & 0.1955
    & 19.4792 & 0.5894 & 0.4059 & 0.2018 \\
    QuerySplat
    & \secondcell{24.9523} & \secondcell{0.7625} & 0.2803 & 0.1604
    & \secondcell{22.5033} & \secondcell{0.6871} & {0.3606} & 0.2036
    & \secondcell{22.7817} & \secondcell{0.6950} & {0.3568} & 0.2018
    & \secondcell{23.4124} & \secondcell{0.7149} & {0.3325} & 0.1886 \\
    {OffTheGrid}
    & {23.5665} & {0.7536} & \secondcell{0.2474} & {0.1156}
    & {20.0888} & {0.6396} & {0.3362} & \secondcell{0.1433}
    & {20.3672} & {0.6473} & {0.3274} & {0.1406}
    & {21.3408} & {0.6802} & \secondcell{0.3037} & {0.1332} \\
    {SplatWeaver}
    & {20.6595} & {0.6220} & {0.2787} & {0.1182}
    & {18.8209} & {0.5726} & \secondcell{0.3330} & {0.1463}
    & {19.5237} & {0.5950} & \secondcell{0.3163} & \secondcell{0.1345}
    & {19.6680} & {0.5965} & {0.3093} & \secondcell{0.1330} \\
    {EcoSplat}
    & {22.9852} & {0.7383} & \bestcell{0.2192} & {0.1347}
    & {18.2907} & {0.5042} & {0.3790} & {0.2117}
    & {18.3998} & {0.5055} & {0.3752} & {0.2103}
    & {19.8919} & {0.5827} & {0.3245} & {0.1856} \\
    \textbf{SampleSplat}
    & \bestcell{25.0869} & \bestcell{0.7813} & {0.2566} & \secondcell{0.1018}
    & \bestcell{22.7937} & \bestcell{0.7100} & \bestcell{0.3022} & \bestcell{0.1115}
    & \bestcell{23.2350} & \bestcell{0.7216} & \bestcell{0.2881} & \bestcell{0.1049}
    & \bestcell{23.7052} & \bestcell{0.7376} & \bestcell{0.2823} & \bestcell{0.1061} \\
    \midrule
    \multicolumn{17}{l}{\textit{GT Tgt. Pose}} \\
    \addlinespace[2pt]
    NoPoSplat
    & \bestcell{26.1056} & \bestcell{0.8284} & \secondcell{0.1534} & \bestcell{0.0761}
    & - & - & - & -
    & - & - & - & -
    & - & - & - & - \\
    YoNoSplat
    & 21.5974 & 0.6319 & 0.3662 & 0.2029
    & \secondcell{19.7154} & \secondcell{0.5683} & {0.4110} & {0.2199}
    & \secondcell{19.8954} & \secondcell{0.5738} & {0.4037} & {0.2164}
    & \secondcell{20.4027} & \secondcell{0.5913} & {0.3936} & {0.2131} \\
    {F4Splat}
    & {22.1813} & {0.6924} & \bestcell{0.1469} & \secondcell{0.0810}
    & {19.0490} & {0.5336} & \bestcell{0.2905} & \secondcell{0.1649}
    & {19.3124} & {0.5461} & \bestcell{0.2806} & \secondcell{0.1612}
    & {20.1809} & {0.5907} & \bestcell{0.2393} & \secondcell{0.1357} \\
    {C3G}
    & {15.5336} & {0.4331} & {0.5663} & {0.2855}
    & {15.1811} & {0.4433} & {0.6224} & {0.3711}
    & {15.2102} & {0.4437} & {0.6211} & {0.3703}
    & {15.3083} & {0.4400} & {0.6033} & {0.3423} \\
    \textbf{SampleSplat}
    & \secondcell{25.9471} & \secondcell{0.8088} & {0.2507} & {0.1015}
    & \bestcell{22.5389} & \bestcell{0.6994} & \secondcell{0.3071} & \bestcell{0.1121}
    & \bestcell{22.8296} & \bestcell{0.7089} & \secondcell{0.2930} & \bestcell{0.1055}
    & \bestcell{23.7719} & \bestcell{0.7390} & \secondcell{0.2836} & \bestcell{0.1064} \\
    \midrule
    \multicolumn{17}{l}{\textit{GT Tgt. Pose + op}} \\
    \addlinespace[2pt]
    NoPoSplat
    & \bestcell{27.3379} & \bestcell{0.8622} & \bestcell{0.1445} & \bestcell{0.0755}
    & - & - & - & -
    & - & - & - & -
    & - & - & - & - \\
    YoNoSplat
    & 23.5682 & 0.7090 & 0.3382 & 0.1997
    & \secondcell{21.8336} & \secondcell{0.6626} & \secondcell{0.3731} & \secondcell{0.2146}
    & \secondcell{22.1791} & \secondcell{0.6732} & \secondcell{0.3637} & \secondcell{0.2111}
    & \secondcell{22.5270} & \secondcell{0.6816} & \secondcell{0.3583} & \secondcell{0.2085} \\
    {C3G}
    & {18.6900} & {0.4774} & {0.3241} & {0.1739}
    & {17.6309} & {0.4392} & {0.4641} & {0.2981}
    & {17.7259} & {0.4427} & {0.4623} & {0.2961}
    & {18.0156} & {0.4531} & {0.4168} & {0.2560} \\
    \textbf{SampleSplat}
    & \secondcell{26.8498} & \secondcell{0.8350} & \secondcell{0.2406} & \secondcell{0.0984}
    & \bestcell{24.3269} & \bestcell{0.7753} & \bestcell{0.2817} & \bestcell{0.1082}
    & \bestcell{24.9457} & \bestcell{0.7905} & \bestcell{0.2664} & \bestcell{0.1021}
    & \bestcell{25.3741} & \bestcell{0.8003} & \bestcell{0.2629} & \bestcell{0.1029} \\
    \bottomrule
    \end{tabular}%
    }
    \end{table*}
\begin{table*}[!t]
    \centering
    \vspace{-10pt}
    \setlength{\tabcolsep}{2.2pt}
    \caption{
    \textbf{Quantitative evaluation of dense-view novel-view synthesis.}
    PSNR, SSIM, LPIPS, and DISTS are reported under different context-view settings.
    The \protect\besttext{best} and \protect\secondtext{second-best} results are highlighted
    for each metric and setting within each pose group.
    }
    \label{tab:dense_view_nvs}
    \resizebox{\textwidth}{!}{%
    \begin{tabular}{l*{16}{c}}
    \toprule
    Method
    & \multicolumn{4}{c}{16 views}
    & \multicolumn{4}{c}{24 views}
    & \multicolumn{4}{c}{32 views}
    & \multicolumn{4}{c}{Avg.} \\
    \cmidrule(lr){2-5}
    \cmidrule(lr){6-9}
    \cmidrule(lr){10-13}
    \cmidrule(lr){14-17}
    & \textbf{PSNR} $\boldsymbol{\uparrow}$
    & \textbf{SSIM} $\boldsymbol{\uparrow}$
    & \textbf{LPIPS} $\boldsymbol{\downarrow}$
    & \textbf{DISTS} $\boldsymbol{\downarrow}$
    & \textbf{PSNR} $\boldsymbol{\uparrow}$
    & \textbf{SSIM} $\boldsymbol{\uparrow}$
    & \textbf{LPIPS} $\boldsymbol{\downarrow}$
    & \textbf{DISTS} $\boldsymbol{\downarrow}$
    & \textbf{PSNR} $\boldsymbol{\uparrow}$
    & \textbf{SSIM} $\boldsymbol{\uparrow}$
    & \textbf{LPIPS} $\boldsymbol{\downarrow}$
    & \textbf{DISTS} $\boldsymbol{\downarrow}$
    & \textbf{PSNR} $\boldsymbol{\uparrow}$
    & \textbf{SSIM} $\boldsymbol{\uparrow}$
    & \textbf{LPIPS} $\boldsymbol{\downarrow}$
    & \textbf{DISTS} $\boldsymbol{\downarrow}$ \\
    \midrule
    \multicolumn{17}{l}{\textit{Model-predicted Tgt. Pose}} \\
    \addlinespace[2pt]
    AnySplat
    & 19.5267 & 0.5852 & {0.3424} & {0.1536}
    & 18.9490 & 0.5623 & {0.3720} & {0.1706}
    & 19.1401 & 0.5700 & {0.3683} & {0.1710}
    & 19.2052 & 0.5725 & {0.3609} & {0.1651} \\
    World-Mirror
    & 17.8508 & 0.5258 & 0.4554 & 0.2184
    & 16.8180 & 0.4869 & 0.5048 & 0.2528
    & 16.6980 & 0.4869 & 0.5121 & 0.2613
    & 17.1223 & 0.4999 & 0.4908 & 0.2442 \\
    DA3
    & 19.9914 & 0.6041 & 0.3865 & 0.1898
    & 19.5734 & 0.5900 & 0.4062 & 0.2004
    & 19.5481 & 0.5896 & 0.4051 & 0.1976
    & 19.7043 & 0.5946 & 0.3993 & 0.1959 \\
    QuerySplat
    & \secondcell{22.1057} & \secondcell{0.6677} & 0.3871 & 0.2212
    & \secondcell{20.6022} & \secondcell{0.6136} & 0.4440 & 0.2604
    & \secondcell{20.4524} & \secondcell{0.6092} & 0.4486 & 0.2632
    & \secondcell{21.0534} & \secondcell{0.6302} & 0.4266 & 0.2483 \\
    {OffTheGrid}
    & {20.1584} & {0.6390} & {0.3344} & {0.1454}
    & {18.9827} & {0.5893} & {0.3762} & {0.1638}
    & {19.0061} & {0.5904} & {0.3756} & {0.1656}
    & {19.3824} & {0.6062} & {0.3621} & {0.1583} \\
    {SplatWeaver}
    & {19.9639} & {0.6150} & \secondcell{0.3076} & \secondcell{0.1331}
    & {19.0056} & {0.5730} & \secondcell{0.3458} & \secondcell{0.1545}
    & {19.0854} & {0.5779} & \secondcell{0.3426} & \secondcell{0.1536}
    & {19.3516} & {0.5887} & \secondcell{0.3320} & \secondcell{0.1471} \\
    {EcoSplat}
    & {16.8324} & {0.4251} & {0.4519} & {0.2606}
    & {14.6389} & {0.3294} & {0.5622} & {0.3424}
    & {14.3856} & {0.3202} & {0.5761} & {0.3584}
    & {15.2856} & {0.3583} & {0.5301} & {0.3205} \\
    \textbf{SampleSplat}
    & \bestcell{23.6824} & \bestcell{0.7414} & \bestcell{0.2538} & \bestcell{0.0942}
    & \bestcell{22.2651} & \bestcell{0.6918} & \bestcell{0.2917} & \bestcell{0.1110}
    & \bestcell{22.0092} & \bestcell{0.6839} & \bestcell{0.2958} & \bestcell{0.1116}
    & \bestcell{22.6523} & \bestcell{0.7057} & \bestcell{0.2805} & \bestcell{0.1056} \\
    \midrule
    \multicolumn{17}{l}{\textit{GT Tgt. Pose}} \\
    \addlinespace[2pt]
    YoNoSplat
    & \secondcell{19.4427} & \secondcell{0.5564} & {0.4145} & {0.2220}
    & \secondcell{18.2772} & \secondcell{0.5189} & {0.4562} & \secondcell{0.2471}
    & \secondcell{18.2001} & \secondcell{0.5171} & {0.4568} & \secondcell{0.2479}
    & \secondcell{18.6400} & \secondcell{0.5308} & {0.4425} & {0.2390} \\
    {F4Splat}
    & {18.3719} & {0.4998} & \secondcell{0.3310} & \secondcell{0.1920}
    & {16.6099} & {0.4134} & \secondcell{0.4286} & {0.2520}
    & {16.5438} & {0.4114} & \secondcell{0.4334} & {0.2545}
    & {17.1752} & {0.4415} & \secondcell{0.3977} & \secondcell{0.2328} \\
    {C3G}
    & {14.6760} & {0.4392} & {0.6444} & {0.4166}
    & {13.4284} & {0.4085} & {0.6816} & {0.5105}
    & {13.1898} & {0.4030} & {0.6883} & {0.5269}
    & {13.7647} & {0.4169} & {0.6714} & {0.4847} \\
    \textbf{SampleSplat}
    & \bestcell{22.5594} & \bestcell{0.6918} & \bestcell{0.2730} & \bestcell{0.0962}
    & \bestcell{21.1138} & \bestcell{0.6432} & \bestcell{0.3120} & \bestcell{0.1133}
    & \bestcell{20.9945} & \bestcell{0.6403} & \bestcell{0.3124} & \bestcell{0.1133}
    & \bestcell{21.5559} & \bestcell{0.6585} & \bestcell{0.2991} & \bestcell{0.1076} \\
    \midrule
    \multicolumn{17}{l}{\textit{GT Tgt. Pose + op}} \\
    \addlinespace[2pt]
    YoNoSplat
    & \secondcell{21.9148} & \secondcell{0.6655} & \secondcell{0.3690} & \secondcell{0.2155}
    & \secondcell{20.5551} & \secondcell{0.6225} & \secondcell{0.4091} & \secondcell{0.2403}
    & \secondcell{20.4984} & \secondcell{0.6229} & \secondcell{0.4102} & \secondcell{0.2411}
    & \secondcell{20.9894} & \secondcell{0.6370} & \secondcell{0.3961} & \secondcell{0.2323} \\
    {C3G}
    & {16.7148} & {0.4105} & {0.5220} & {0.3460}
    & {14.7838} & {0.3542} & {0.6211} & {0.4399}
    & {14.5857} & {0.3469} & {0.6335} & {0.4539}
    & {15.3614} & {0.3705} & {0.5922} & {0.4133} \\
    \textbf{SampleSplat}
    & \bestcell{25.1504} & \bestcell{0.7958} & \bestcell{0.2586} & \bestcell{0.0987}
    & \bestcell{23.6828} & \bestcell{0.7571} & \bestcell{0.2924} & \bestcell{0.1143}
    & \bestcell{23.5985} & \bestcell{0.7572} & \bestcell{0.2917} & \bestcell{0.1143}
    & \bestcell{24.1439} & \bestcell{0.7700} & \bestcell{0.2809} & \bestcell{0.1091} \\
    \bottomrule
    \end{tabular}%
    }
    \end{table*}

\subsection{Experimental Setup}
\paragraph{Training Settings}
We initialize from DA3-GIANT-1.1~\citep{lin2025depth}, keeping its geometry backbone and camera head frozen. Training uses variable image resolutions, with input views sampled uniformly from $\{1,2,4,6,8\}$ and six target views per sample. We train for 60K iterations on four NVIDIA H100 80GB GPUs with a batch size of one per GPU. Detailed configurations are provided in Appendix~\ref{app:training_details}.

\paragraph{Datasets}
We train on the official training splits of DL3DV-10K~\citep{ling2024dl3dv} and a subset of UCO3D~\citep{liu2025uncommon}, drawing $80\%$ of training samples from DL3DV-10K and $20\%$ from UCO3D. DL3DV-10K contains diverse indoor and outdoor scene videos, while UCO3D provides object-centric multi-view videos. We evaluate on the official test splits of DL3DV-10K and RealEstate10K~\citep{zhou2018stereo}, a real-estate video dataset.

\paragraph{Baselines}
We compare our method with representative approaches to RGB-only NVS under both multi-view and monocular input settings.
% , and further evaluate relative camera pose estimation.
\textbf{(1) For multi-view NVS,} we compare with AnySplat~\citep{jiang2025anysplat}, NoPoSplat~\citep{ye2025noposplat}, YoNoSplat~\citep{ye2026yonosplat}, 
% InstantSplat~\citep{instantsplat}, 
SPFSplat~\citep{spfsplat}, QuerySplat~\citep{li2026querysplat},
%  VGGT~\citep{wang2025vggt}, 
Depth Anything 3 ~\citep{lin2025depth}, WorldMirror~\citep{worldmirror}, OffTheGrid~\citep{moreau2026off}, SplatWeaver~\citep{wan2026splatweaver}, EcoSplat~\citep{park2025ecosplat}, F4Splat~\citep{kim2026f4splat}, and C3G~\citep{an2025c3g}.
% and WorldMirror 2.0~\citep{team2026hy}.
\textbf{(2) For monocular NVS,} we compare with AnySplat~\citep{jiang2025anysplat}, WorldMirror~\citep{worldmirror}, SHARP~\citep{sharp}, UniSHARP~\citep{song2026unisharp}, InfiniSplat~\citep{infinisplat}, and Depth Anything 3~\citep{lin2025depth}.

\paragraph{Evaluation Metrics}
We assess the quality of novel-view synthesis using PSNR, SSIM~\citep{wang2004image}, LPIPS~\citep{zhang2018unreasonable}, and DISTS~\citep{ding2020image}.

\subsection{Main Results}

\paragraph{Multi-view Novel View Synthesis}
We evaluate SampleSplat on the 140-scene DL3DV-10K benchmark under three target-pose protocols, excluding target views from reconstruction. Baseline configurations and evaluation protocols are detailed in Appendix~\ref{app:evaluation_protocol}.

Table~\ref{tab:sparse_view_nvs} compares sparse-view synthesis with 2, 6, and 8 context views. With model-predicted target poses, SampleSplat achieves the highest PSNR and SSIM at all three view counts
and the lowest LPIPS and DISTS at 6 and 8 views, averaging 23.71~dB PSNR.

With ground-truth target poses, SampleSplat leads in PSNR, SSIM, and DISTS at 6 and 8 views, while
NoPoSplat leads in these metrics at 2 views. F4Splat achieves the lowest LPIPS at all three view
counts under this protocol. Optional target-pose alignment increases SampleSplat's average PSNR from 23.77 to 25.37~dB.

Table~\ref{tab:dense_view_nvs} evaluates dense-view synthesis with 16, 24, and 32 context views. SampleSplat leads on every metric and view count under all three protocols. Its average PSNR exceeds the strongest baseline by 1.60~dB with predicted poses, 2.92~dB with ground-truth poses, and 3.15~dB with alignment.
Notably, SampleSplat is trained with at most 8 context views
yet achieves superior performance with up to 32 views,
demonstrating its \textbf{ability to generalize beyond the
training range of input view counts}.

NoPoSplat reconstructs a different field of view from the original image and is evaluated against cropped ground truth. As shown in Figure~\ref{fig:nvs_vis}, its reconstruction exhibits \textbf{a substantial loss of information from the original field of view}.
To control for differences in input field of view, we compare SampleSplat and QuerySplat using both full images and matched center crops. As shown in Appendix~\ref{app:rebuttal_fov}, SampleSplat outperforms QuerySplat on all four metrics in both settings with 2, 6, and 8 context views.

\begin{table*}[t!]
\centering
\caption{{Budget-matched comparison with EcoSplat and F4Splat at $256\times256$. Input field of view, resolution, and Gaussian count are matched within each comparison.}}
\label{tab:matched_ecosplat_f4splat}
\resizebox{\textwidth}{!}{%
\begin{tabular}{l*{8}{c}}
\toprule
& \multicolumn{4}{c}{2 views} & \multicolumn{4}{c}{6 views} \\
\cmidrule(lr){2-5}\cmidrule(lr){6-9}
Method & PSNR $\uparrow$ & SSIM $\uparrow$ & LPIPS $\downarrow$ & DISTS $\downarrow$ & PSNR $\uparrow$ & SSIM $\uparrow$ & LPIPS $\downarrow$ & DISTS $\downarrow$ \\
\midrule
& \# GS = 52K & & & & \# GS = 157K & & & \\
EcoSplat & 22.9852 & 0.7383 & 0.2192 & 0.1347 & 18.2907 & 0.5042 & 0.3790 & 0.2117 \\
\textbf{SampleSplat} & \textbf{27.6324} & \textbf{0.8898} & \textbf{0.1022} & \textbf{0.0655} & \textbf{24.5186} & \textbf{0.8062} & \textbf{0.1476} & \textbf{0.0861} \\
\addlinespace[2pt]
& \# GS = 66K & & & & \# GS = 197K & & & \\
EcoSplat & 23.2561 & 0.7501 & 0.2052 & 0.1266 & 18.3037 & 0.5052 & 0.3728 & 0.2063 \\
F4Splat & 22.0873 & 0.6899 & 0.1630 & 0.0937 & 19.0203 & 0.5326 & 0.2978 & 0.1714 \\
\textbf{SampleSplat} & \textbf{27.7030} & \textbf{0.8935} & \textbf{0.0977} & \textbf{0.0635} & \textbf{24.4039} & \textbf{0.8054} & \textbf{0.1475} & \textbf{0.0860} \\
\addlinespace[2pt]
& \# GS = 79K & & & & \# GS = 236K & & & \\
F4Splat & 22.1050 & 0.6905 & 0.1585 & 0.0901 & 19.0295 & 0.5331 & 0.2948 & 0.1691 \\
\textbf{SampleSplat} & \textbf{27.5550} & \textbf{0.8931} & \textbf{0.0976} & \textbf{0.0637} & \textbf{24.2420} & \textbf{0.8027} & \textbf{0.1494} & \textbf{0.0870} \\
\addlinespace[2pt]
& \# GS = 92K & & & & \# GS = 275K & & & \\
EcoSplat & 23.6817 & 0.7715 & 0.1809 & 0.1128 & 18.3411 & 0.5079 & 0.3626 & 0.1988 \\
\textbf{SampleSplat} & \textbf{27.3487} & \textbf{0.8911} & \textbf{0.0988} & \textbf{0.0646} & \textbf{24.0709} & \textbf{0.7992} & \textbf{0.1520} & \textbf{0.0884} \\
\addlinespace[2pt]
& \# GS = 105K & & & & \# GS = 315K & & & \\
F4Splat & 22.1369 & 0.6914 & 0.1517 & 0.0844 & 19.0410 & 0.5336 & 0.2917 & 0.1662 \\
\textbf{SampleSplat} & \textbf{27.1296} & \textbf{0.8885} & \textbf{0.1006} & \textbf{0.0657} & \textbf{23.9077} & \textbf{0.7954} & \textbf{0.1549} & \textbf{0.0899} \\
\addlinespace[2pt]
& \# GS = 131K & & & & \# GS = 394K & & & \\
EcoSplat & 24.1884 & 0.7922 & 0.1534 & 0.0999 & 18.3983 & 0.5084 & 0.3686 & 0.2100 \\
F4Splat & 22.1813 & 0.6924 & 0.1469 & 0.0810 & 19.0490 & 0.5336 & 0.2905 & 0.1649 \\
\textbf{SampleSplat} & \textbf{26.7258} & \textbf{0.8826} & \textbf{0.1046} & \textbf{0.0682} & \textbf{23.6171} & \textbf{0.7879} & \textbf{0.1607} & \textbf{0.0930} \\
\bottomrule
\end{tabular}%
}
\end{table*}

\begin{figure}[!b]
    \centering
    \includegraphics[width=0.9\linewidth]{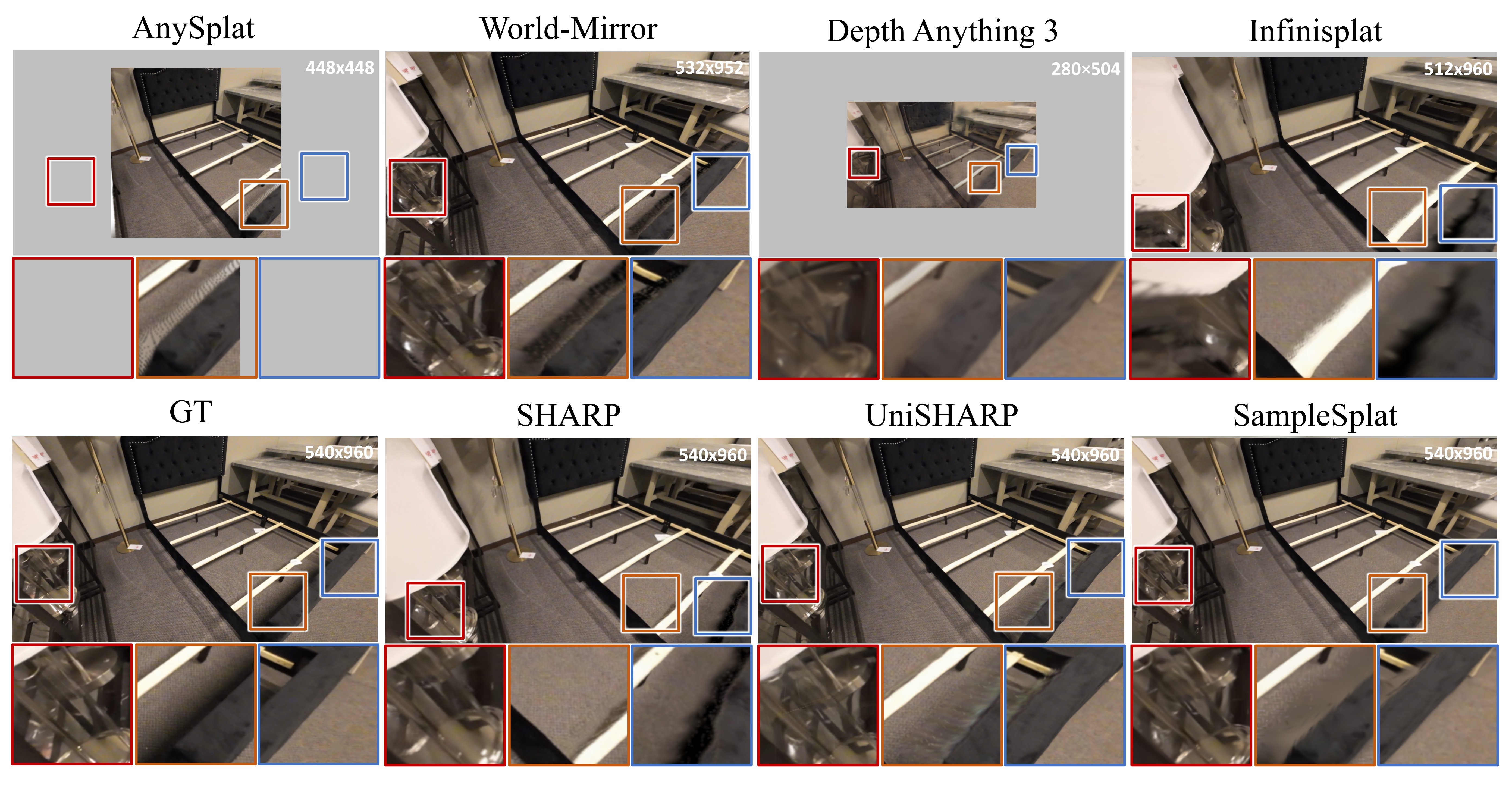}
    \caption{\textbf{Qualitative comparison of monocular novel-view synthesis on DL3DV.} SampleSplat produces renderings with finer textures and sharper object boundaries while preserving the original input resolution.}
    \label{fig:mono_vis}
\end{figure}

\paragraph{Monocular Novel View Synthesis}
Table~\ref{tab:single_view_nvs} compares monocular novel-view synthesis on DL3DV. Our method achieves the best PSNR, SSIM, and LPIPS, surpassing UniSHARP by 4.01~dB in PSNR while maintaining competitive DISTS. It runs at 90.97~ms per image, substantially faster than SHARP, UniSHARP, and InfiniSplat, without requiring ground-truth camera intrinsics.

\subsection{Gaussian Budget and Efficiency Analysis}

\begin{table*}[t!]
\centering
\caption{{Budget-matched comparison with OffTheGrid at $518\times518$. Input field of view, resolution, and Gaussian count are matched within each comparison.}}
\label{tab:matched_offthegrid}
\resizebox{\textwidth}{!}{%
\begin{tabular}{l*{8}{c}}
\toprule
& \multicolumn{4}{c}{2 views} & \multicolumn{4}{c}{6 views} \\
\cmidrule(lr){2-5}\cmidrule(lr){6-9}
Method & PSNR $\uparrow$ & SSIM $\uparrow$ & LPIPS $\downarrow$ & DISTS $\downarrow$ & PSNR $\uparrow$ & SSIM $\uparrow$ & LPIPS $\downarrow$ & DISTS $\downarrow$ \\
\midrule
& \# GS = 44K & & & & \# GS = 131K & & & \\
OffTheGrid & 23.6292 & 0.7493 & 0.2672 & 0.1386 & 20.2338 & 0.6416 & 0.3488 & 0.1607 \\
\textbf{SampleSplat} & \textbf{25.9987} & \textbf{0.8201} & \textbf{0.2351} & \textbf{0.1105} & \textbf{23.6354} & \textbf{0.7471} & \textbf{0.2669} & \textbf{0.1145} \\
\addlinespace[2pt]
& \# GS = 77K & & & & \# GS = 230K & & & \\
OffTheGrid & 23.5665 & 0.7536 & 0.2474 & 0.1156 & 20.0888 & 0.6396 & 0.3362 & 0.1433 \\
\textbf{SampleSplat} & \textbf{26.7233} & \textbf{0.8377} & \textbf{0.2179} & \textbf{0.1055} & \textbf{23.6733} & \textbf{0.7502} & \textbf{0.2644} & \textbf{0.1132} \\
\addlinespace[2pt]
& \# GS = 88K & & & & \# GS = 263K & & & \\
OffTheGrid & 23.6090 & 0.7546 & 0.2375 & 0.1110 & 20.1010 & 0.6391 & 0.3298 & 0.1394 \\
\textbf{SampleSplat} & \textbf{26.6986} & \textbf{0.8376} & \textbf{0.2186} & \textbf{0.1060} & \textbf{23.5976} & \textbf{0.7485} & \textbf{0.2663} & \textbf{0.1141} \\
\bottomrule
\end{tabular}%
}
\end{table*}

\begin{figure}[!b]
    \centering
    \vspace{-10pt}
    \includegraphics[width=\linewidth]{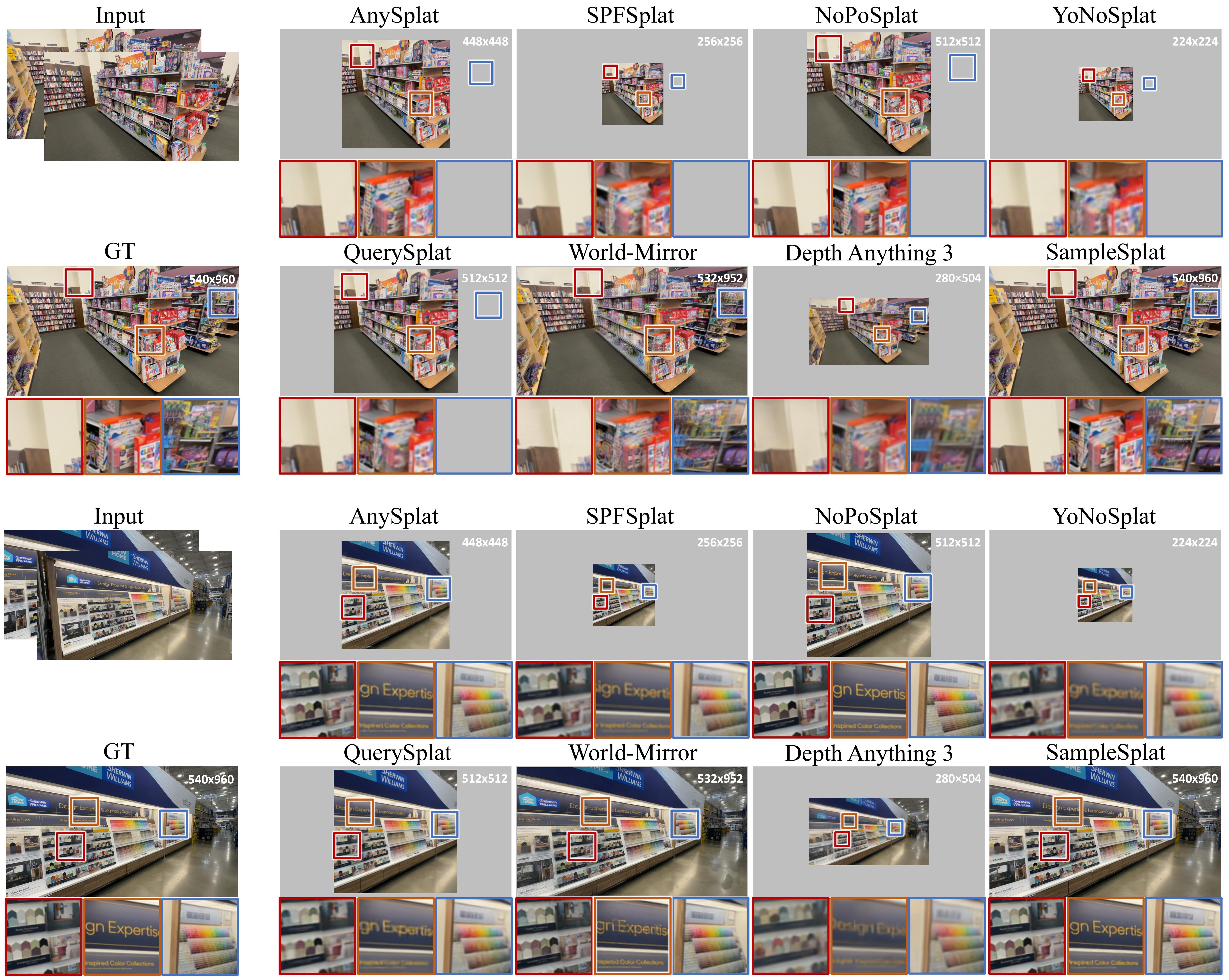}
    \caption{\textbf{Qualitative comparison of novel-view synthesis on DL3DV with two context views.} SampleSplat produces renderings with finer textures and sharper object boundaries while preserving the original input resolution.}
    \label{fig:nvs_vis}
\end{figure}

\paragraph{Matched Gaussian Budget Comparison}
To assess Gaussian budget utilization, we compare SampleSplat with EcoSplat and F4Splat at $256\times256$ and with OffTheGrid at $518\times518$ using 2 and 6 context views. Within each comparison, we match the input field of view, resolution, and Gaussian count. Tables~\ref{tab:matched_ecosplat_f4splat} and~\ref{tab:matched_offthegrid} show that SampleSplat consistently \textbf{makes better use of the same Gaussian budget}, achieving higher PSNR and SSIM and lower LPIPS and DISTS than all evaluated baselines at every matched budget in both the two-view and six-view settings.

\paragraph{Qualitative Comparisons}
Figures~\ref{fig:nvs_vis} and~\ref{fig:mono_vis} present qualitative comparisons of novel-view synthesis under multi-view and monocular input settings, respectively. SampleSplat preserves fine textures, reduces ghosting, and maintains sharp boundaries in the multi-view setting, while producing visually coherent novel views from a single input image in the monocular setting.

\paragraph{Reconstruction Efficiency}
As shown in Table~\ref{tab:single_view_nvs}, SampleSplat achieves the best PSNR, SSIM, and LPIPS using only 64,800 Gaussians, the fewest among the compared methods. It processes a $540\times960$ image in 90.97~ms, approximately $2.6\times$ faster than UniSHARP while using $16\times$ fewer Gaussians, demonstrating a favorable balance between quality, inference time, and representation size.

\begin{table}[!t]
\centering
\caption{\textbf{Monocular novel-view synthesis quality and reconstruction efficiency on DL3DV.}
The \protect\besttext{best} and \protect\secondtext{second-best} results are highlighted.}
\label{tab:single_view_nvs}
\setlength{\tabcolsep}{4pt}
\renewcommand{\arraystretch}{1.10}
\small
\begin{tabular*}{\linewidth}{@{\extracolsep{\fill}}llccccrr@{}}
\toprule
Method & Resolution & \multicolumn{4}{c}{Synthesis quality} & \multicolumn{2}{c}{Efficiency} \\
\cmidrule(lr){3-6}\cmidrule(l){7-8}
& & PSNR $\uparrow$ & SSIM $\uparrow$ & LPIPS $\downarrow$ & DISTS $\downarrow$ & Time (ms)  & \#GS  \\
\midrule
AnySplat & $448\times448$ & 13.5546 & 0.4537 & 0.4776 & 0.1960 & 79.44 & 183,944 \\
WorldMirror & $532\times952$ & 17.2398 & 0.5202 & 0.3854 & \secondcell{0.1090} & \secondcell{75.51} & 419,504 \\
SHARP & $540\times960$ orig. & 17.4346 & 0.5417 & 0.3937 & 0.1270 & 3203.08 & 1,179,648 \\
UniSHARP & $540\times960$ orig. & 17.9997 & 0.5741 & \secondcell{0.3480} & \bestcell{0.1003} & 238.89 & 1,036,800 \\
InfiniSplat & $512\times960$ & 15.4821 & 0.5091 & 0.4683 & 0.1678 & 246.06 & 1,479,792 \\
DA3 & $280\times504$ & 17.0894 & 0.5282 & 0.5290 & 0.2612 & \bestcell{66.10} & \secondcell{113,758} \\
QuerySplat & $512\times512$ & \secondcell{21.9168} & \secondcell{0.6710} & 0.3563 & 0.1849 & 697.13 & 524,288 \\
\midrule
\textbf{SampleSplat} & $540\times960$ orig. & \bestcell{22.0145} & \bestcell{0.7039} & \bestcell{0.3215} & 0.1263 & 90.97 & \bestcell{64,800} \\
\bottomrule
\end{tabular*}
\end{table}

\begin{table*}[!t]
\centering
\vspace{-10pt}
\caption{\textbf{Ablation study on DL3DV.} Results are reported with 2, 6, and 8 context views. PT denotes the Point Transformer.}
\label{tab:ablation}
\setlength{\tabcolsep}{3pt}
\resizebox{\linewidth}{!}{%
\begin{tabular}{lll*{12}{c}}
\toprule
Variant & {Anchor} & {Offset} & \multicolumn{4}{c}{2 Views} & \multicolumn{4}{c}{6 Views} & \multicolumn{4}{c}{8 Views} \\
\cmidrule(lr){4-7}\cmidrule(lr){8-11}\cmidrule(lr){12-15}
& {Selection} & {Distribution} & PSNR $\uparrow$ & SSIM $\uparrow$ & LPIPS $\downarrow$ & DISTS $\downarrow$
& PSNR $\uparrow$ & SSIM $\uparrow$ & LPIPS $\downarrow$ & DISTS $\downarrow$
& PSNR $\uparrow$ & SSIM $\uparrow$ & LPIPS $\downarrow$ & DISTS $\downarrow$ \\
\midrule
% Settings: dl3dv_10_ctx_2v_tgt_4v, dl3dv_60_ctx_6v_tgt_8v, dl3dv_60_ctx_8v_tgt_8v.
DA3 &  &  & 18.9184 & 0.5645 & 0.4251 & 0.2072 & 19.6471 & 0.5992 & 0.4013 & 0.2025 & 19.8720 & 0.6045 & 0.3914 & 0.1955 \\
\midrule
w/o PT &  &  & 23.7559 & 0.7490 & 0.2997 & 0.1316 & 20.9398 & 0.6608 & 0.3656 & 0.1541 & 21.3544 & 0.6739 & 0.3542 & 0.1491 \\
w/o GS Depth &  &  & 19.3305 & 0.5706 & 0.4281 & 0.1731 & 16.4493 & 0.4815 & 0.5424 & 0.2634 & 16.6622 & 0.4884 & 0.5407 & 0.2774 \\
w/o Sampling & {Once each} & {No offsets} & 23.6646 & 0.7195 & 0.3048 & 0.1284 & 22.2199 & 0.6793 & 0.3365 & 0.1404 & 22.6032 & 0.6903 & 0.3237 & 0.1345 \\
{SampleSplat ($\rho(N)=1$)} & {Learned} & {Learned} & {24.4278} & {0.7616} & {0.2821} & {0.1117} & {22.6913} & {0.7057} & {0.3079} & {0.1150} & {23.1829} & {0.7193} & {0.2912} & {0.1070} \\
Random Sampling & {Learned} & {$\mathcal{N}(0,0.1^2 I)$} & 23.2904 & 0.7130 & 0.3067 & 0.1250 & 21.9627 & 0.6687 & 0.3381 & 0.1334 & 22.3403 & 0.6795 & 0.3254 & 0.1278 \\
{Uniform Distribution} & {Uniform} & {Learned} & {24.7599} & {0.7701} & {0.2731} & {0.1111} & {22.5154} & {0.7017} & {0.3235} & {0.1276} & {22.9345} & {0.7132} & {0.3079} & {0.1201} \\
\midrule
\textbf{SampleSplat} & {Learned} & {Learned} & \textbf{25.0869} & \textbf{0.7813} & \textbf{0.2566} & \textbf{0.1018} & \textbf{22.7937} & \textbf{0.7100} & \textbf{0.3022} & \textbf{0.1115} & \textbf{23.2350} & \textbf{0.7216} & \textbf{0.2881} & \textbf{0.1049} \\
\bottomrule
\end{tabular}%
}
\end{table*}

\begin{figure}[!b]
    \centering
    \includegraphics[width=\linewidth]{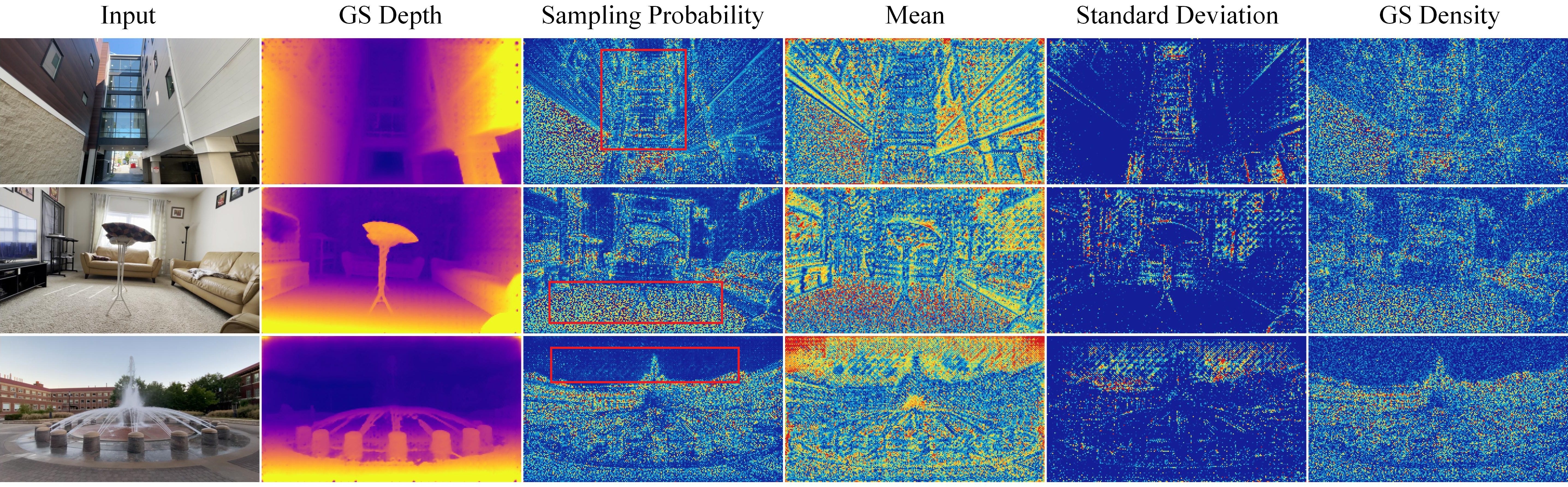}
    \caption{\textbf{Visualization of scene-aware sampling in SampleSplat.}
    The richly textured ground in the second row receives higher sampling probabilities and more Gaussians, while the largely uniform sky in the third row receives fewer, illustrating adaptive budget allocation according to local scene complexity.\textbf{This demonstrates SampleSplat's ability to adaptively allocate Gaussians according to local scene complexity.}}
    \label{fig:noise_vis}
\end{figure}

\subsection{Ablation Studies and Analysis}

\paragraph{Effectiveness of Scene-Aware Sampling}
The full model performs best across all metrics and view counts (Table~\ref{tab:ablation}). The ablations highlight the individual contributions of learned anchor allocation and learned spatial offsets.
The w/o Sampling variant places one Gaussian at each candidate anchor without score-based selection or spatial offsets. At the same Gaussian budget, SampleSplat with $\rho(N)=1$ improves all four metrics across all view settings. Random Sampling replaces only the learned offset distributions with $\mathcal{N}(0,0.1^2 I)$, while Uniform Distribution makes only the anchor selection probabilities uniform. Both retain the same Gaussian budget.
Moreover, standalone DA3 performs substantially worse than SampleSplat, suggesting that our reconstruction and scene-aware sampling design contributes to the gains beyond those provided by the pretrained DA3 priors.

\paragraph{Visual Analysis of Gaussian Allocation}
Figure~\ref{fig:noise_vis} visualizes SampleSplat's learned spatial sampling. GS Depth guides Gaussian placement, while Sampling Probability favors textures and boundaries over flat regions.
The offset mean and standard deviation control sample locations and dispersion, concentrating samples in complex regions and spreading them across flat areas.
GS Density follows this pattern, with fewer Gaussians in flat regions and more near boundaries and complex textures. Despite stochastic fluctuations and uniform mixing, these results demonstrate that \textbf{SampleSplat adaptively allocates Gaussians and adjusts their spatial sampling distributions according to local scene complexity}.

\section{Conclusion}

We presented SampleSplat, a unified feed-forward framework for uncalibrated 3D scene reconstruction from one or multiple images. Its geometry-aware scene representation supports scene-aware probabilistic sampling, which jointly learns Gaussian allocation and 3D placement under a shared budget through reconstruction supervision.
One model supports monocular, sparse-view, and dense-view inputs across varying resolutions and aspect ratios, achieving state-of-the-art novel-view synthesis on DL3DV-10K with efficient inference and budget-efficient Gaussian allocation adapted to local reconstruction demands.
However, SampleSplat relies on the representation quality of the pretrained 3D VFM, and its total Gaussian budget is determined by input size and predefined view-dependent ratios. The framework currently handles only static scenes and does not support 4D Gaussian Splatting.

\bibliography{iclr2027_conference}
\bibliographystyle{iclr2027_conference}

\clearpage
\appendix

\section{Implementation Details}
\label{app:implementation_details}

This section complements the main method description with the training configuration, sampling schedule, and loss formulation. Evaluation protocols and additional experimental results are presented in Sections~\ref{app:evaluation_protocol} and~\ref{app:additional_results}, respectively.

\subsection{Training Details}
\label{app:training_details}

We jointly optimize the feature adapters, GS depth head, fusion modules, Point Transformer, sampler, and Gaussian head.

The temporal sampling window is progressively enlarged from 24--40 to 30--60 frames during the first 10K iterations. For multi-view inputs, additional input views are selected by farthest-point sampling over camera positions, and six target frames are sampled uniformly between the earliest and latest input frames. For single-view inputs, target frames are sampled symmetrically on either side at temporal distances of 1--3, 4--6, and 7--11 frames.

DL3DV samples are randomly processed at $540\times960$, $480\times720$, $480\times640$, or $360\times640$, while UCO3D samples use $960\times540$, $720\times480$, or $640\times480$.

\subsection{Sampling Configuration}
For input view counts $N\in\{1,2,4,6,8\}$, the Gaussian budget ratios $\rho(N)$ are $2.0$, $1.75$, $1.5$, $1.33$, and $1.25$, respectively.
We initialize offset means to zero, standard deviations to $0.1$, and the final layers of the probability and offset-feature heads to zero. Sampling is uniform for the first $1000$ steps, followed by a $1000$-step linear transition using $\operatorname{softmax}(\gamma(t)\mathbf{s})$, with $\gamma(t)$ increasing from zero to one. We use $\eta=\beta=0.1$, $\sigma_{\min}=10^{-4}$, and $\sigma_{\max}=1$. At test time, we use the learned distribution with a fixed random seed.

\subsection{Training Objective}
\label{app:loss_details}
Let $\widehat{I}_v=\mathcal{R}(\mathcal{G},\widehat{T}_v,\widehat{K}_v)$ denote the rendered image. We supervise both input-view reconstruction and target-view synthesis. For a view set $\mathcal{S}$, the rendering loss is
\begin{equation}
\begin{aligned}
 \mathcal{L}_{\mathrm{render}}(\mathcal{S})
 =\frac{1}{|\mathcal{S}|}\sum_{v\in\mathcal{S}}\Bigl[
 &\|\widehat{I}_v-I_v\|_1\\
 &+\lambda_{\mathrm{perc}}\mathcal{L}_{\mathrm{perc}}
 (\mathcal{D}_{1/2}(\widehat{I}_v),\mathcal{D}_{1/2}(I_v))\Bigr].
\end{aligned}
\label{eq:render_loss}
\end{equation}
Here, $\mathcal{D}_{1/2}$ downsamples images by a factor of two, and $\mathcal{L}_{\mathrm{perc}}$ measures weighted L1 differences in image space and frozen VGG-19 features. Half-resolution perceptual supervision reduces memory usage.

We additionally regularize normalized inverse depth, $\widetilde{d}_i=\widehat{D}_i^{-1}/\operatorname{mean}(\widehat{D}_i^{-1})$, with an edge-aware smoothness loss:
\begin{equation}
 \mathcal{L}_{\mathrm{smooth}}=\frac{1}{N}\sum_{i=1}^{N}
 \left\langle
 |\partial_x\widetilde{d}_i|e^{-\|\partial_x I_i\|_{1,c}}
 +|\partial_y\widetilde{d}_i|e^{-\|\partial_y I_i\|_{1,c}}
 \right\rangle,
 \label{eq:smooth_loss}
\end{equation}
where $\langle\cdot\rangle$ denotes spatial averaging and $\|\cdot\|_{1,c}$ denotes the channel-wise mean absolute value. The total objective is given in Eq.~\eqref{eq:total_loss}.

We use $\lambda_{\mathrm{perc}}=0.5$ and $\lambda_{\mathrm{smooth}}=0.01$.

\section{Evaluation Protocol}
\label{app:evaluation_protocol}

We describe the baseline preprocessing and target-pose settings used for the quantitative and qualitative comparisons.

\subsection{Baseline Configuration and Image Processing}
We compare with recent pose-free 3DGS methods using official pretrained weights and default inference pipelines. Baseline inputs are resized with preserved aspect ratios and cropped as required. Predictions are rescaled to the original image's shorter side and evaluated against ground-truth crops with matching fields of view. SampleSplat supports commonly used resolutions without cropping.

\subsection{Target-Pose Settings}
We report two groups of results according to the source of target-view poses. In the first group, each method predicts target poses without ground-truth camera poses. In the second group, rendering uses ground-truth target poses. For comparison with YoNoSplat and NoPoSplat in this group, we replace only the target poses used by SampleSplat for rendering at inference, retaining the same checkpoint without additional training or fine-tuning. Target views are excluded from scene reconstruction in both settings to prevent information leakage.

Since NoPoSplat is trained with two context views and has limited generalization to larger view counts, we report its results only in the two-view setting.

\section{Additional Results and Analysis}
\label{app:additional_results}

We first evaluate generalization to RealEstate10K, then present additional rendering comparisons on DL3DV and examine how the learned sampler distributes Gaussians. Together, these results connect reconstruction quality with the spatial allocation of the Gaussian budget.

\subsection{Cross-Dataset Generalization}
\label{app:cross_dataset}
\begin{table}[!t]
\centering
\vspace{-10pt}
\setlength{\tabcolsep}{3pt}
\caption{
\textbf{Cross-dataset evaluation on RealEstate10K.}
Results are reported with 6 and 16 context views. Avg. denotes the arithmetic mean across the two view settings.
The \protect\besttext{best} and \protect\secondtext{second-best} results are highlighted for each metric and view count within each target-pose group.
}
\label{tab:re10k_nvs}
\resizebox{\linewidth}{!}{%
\begin{tabular}{l*{12}{c}}
\toprule
Method & \multicolumn{4}{c}{6 views} & \multicolumn{4}{c}{16 views} & \multicolumn{4}{c}{Avg.} \\
\cmidrule(lr){2-5}\cmidrule(lr){6-9}\cmidrule(lr){10-13}
& \textbf{PSNR} $\boldsymbol{\uparrow}$ & \textbf{SSIM} $\boldsymbol{\uparrow}$ & \textbf{LPIPS} $\boldsymbol{\downarrow}$ & \textbf{DISTS} $\boldsymbol{\downarrow}$
& \textbf{PSNR} $\boldsymbol{\uparrow}$ & \textbf{SSIM} $\boldsymbol{\uparrow}$ & \textbf{LPIPS} $\boldsymbol{\downarrow}$ & \textbf{DISTS} $\boldsymbol{\downarrow}$
& \textbf{PSNR} $\boldsymbol{\uparrow}$ & \textbf{SSIM} $\boldsymbol{\uparrow}$ & \textbf{LPIPS} $\boldsymbol{\downarrow}$ & \textbf{DISTS} $\boldsymbol{\downarrow}$ \\
\midrule
\multicolumn{13}{l}{\textit{Model-predicted Tgt. Pose}} \\
\addlinespace[2pt]
AnySplat
& 18.9960 & 0.6396 & 0.2890 & \secondcell{0.1223} & 21.5464 & 0.7306 & \bestcell{0.2181} & \bestcell{0.1019} & 20.2712 & 0.6851 & 0.2536 & \bestcell{0.1121} \\
World-Mirror
& 20.6803 & 0.7197 & 0.2783 & \bestcell{0.1183} & 22.2109 & 0.7830 & 0.2460 & 0.1147 & 21.4456 & 0.7514 & 0.2622 & 0.1165 \\
DA3
& 19.4242 & 0.6768 & 0.3207 & 0.1774 & 20.0889 & 0.6997 & 0.2913 & 0.1578 & 19.7566 & 0.6883 & 0.3060 & 0.1676 \\
QuerySplat
& \secondcell{23.6947} & \secondcell{0.7755} & \bestcell{0.2577} & 0.1589 & \secondcell{25.1994} & \secondcell{0.8162} & 0.2336 & 0.1476 & \secondcell{24.4471} & \secondcell{0.7959} & \secondcell{0.2457} & 0.1533 \\
\textbf{SampleSplat}
& \bestcell{24.4507} & \bestcell{0.8114} & \secondcell{0.2678} & 0.1260 & \bestcell{26.4902} & \bestcell{0.8577} & \secondcell{0.2217} & \secondcell{0.1059} & \bestcell{25.4705} & \bestcell{0.8346} & \bestcell{0.2448} & \secondcell{0.1160} \\
\midrule
\multicolumn{13}{l}{\textit{GT Tgt. Pose}} \\
\addlinespace[2pt]
YoNoSplat
& \secondcell{24.0617} & \secondcell{0.7926} & \bestcell{0.2203} & \secondcell{0.1269} & \secondcell{25.8972} & \secondcell{0.8482} & \bestcell{0.1843} & \secondcell{0.1186} & \secondcell{24.9795} & \secondcell{0.8204} & \bestcell{0.2023} & \secondcell{0.1228} \\
\textbf{SampleSplat}
& \bestcell{25.0146} & \bestcell{0.8274} & \secondcell{0.2473} & \bestcell{0.1187} & \bestcell{26.5223} & \bestcell{0.8580} & \secondcell{0.2205} & \bestcell{0.1053} & \bestcell{25.7685} & \bestcell{0.8427} & \secondcell{0.2339} & \bestcell{0.1120} \\
\bottomrule
\end{tabular}%
}
\end{table}

We evaluate SampleSplat on RealEstate10K~\citep{zhou2018stereo} with 6 and 16 context views to assess generalization beyond its training datasets. SampleSplat is trained on DL3DV-10K and UCO3D without training or fine-tuning on RealEstate10K. Table~\ref{tab:re10k_nvs} reports results grouped by target-pose source. QuerySplat and both GT-pose results use test-time pose alignment; YoNoSplat is trained on RealEstate10K, whereas SampleSplat is not. Alignment uses target images as described in Section~\ref{sec:test_time_pose_alignment}, so these results include test-time optimization.

With model-predicted target poses, SampleSplat achieves the highest PSNR and SSIM at both view counts, exceeding QuerySplat by 0.76 and 1.29~dB in PSNR with 6 and 16 views, respectively. QuerySplat achieves lower LPIPS with 6 views, while AnySplat achieves lower LPIPS with 16 views. World-Mirror and AnySplat obtain the lowest DISTS with 6 and 16 views, respectively.

With ground-truth target poses and alignment, SampleSplat surpasses YoNoSplat in PSNR, SSIM, and DISTS at both view counts, improving PSNR by 0.95 and 0.63~dB with 6 and 16 views, respectively. YoNoSplat, which is trained on RealEstate10K, achieves lower LPIPS. These results demonstrate that SampleSplat generalizes to an unseen dataset while maintaining strong reconstruction quality across view counts.

For baselines requiring cropping, evaluation uses ground-truth crops with matching fields of view, so the reported metrics do not capture information lost outside the cropped region. SampleSplat preserves the original field of view without cropping, retaining \textbf{scene information excluded from cropped evaluations}.

\subsection{Qualitative Comparisons on DL3DV}
\label{app:qualitative_comparison}

\begin{figure}[!ht]
    \centering
    \includegraphics[width=\linewidth]{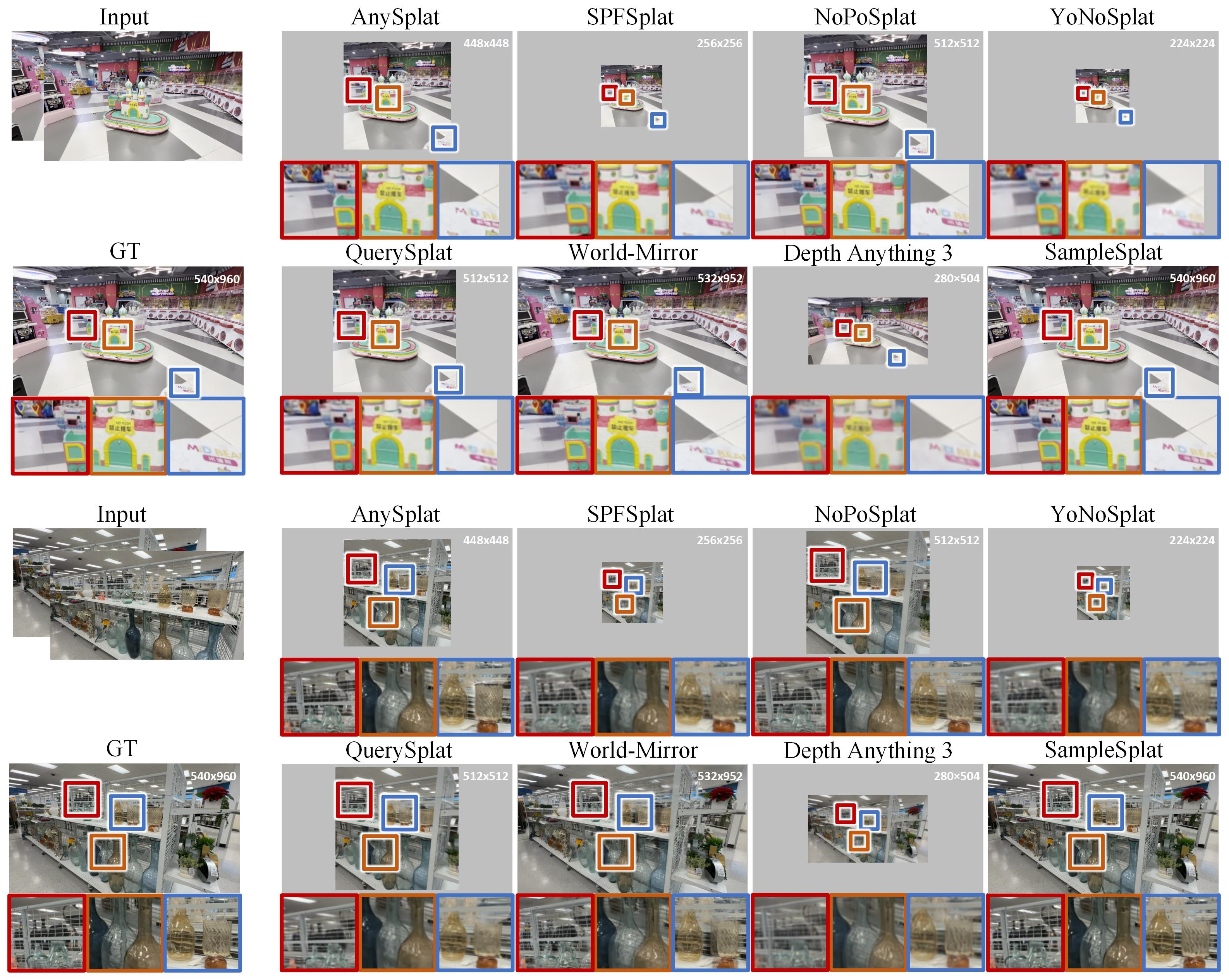}
    \caption{\textbf{Qualitative comparison of novel-view synthesis on DL3DV with 2 context views.} SampleSplat produces renderings with finer textures and sharper object boundaries while preserving the original input resolution.}
    \label{fig:nvs_vis_01}
\end{figure}

\begin{figure}[!ht]
    \centering
    \includegraphics[width=\linewidth]{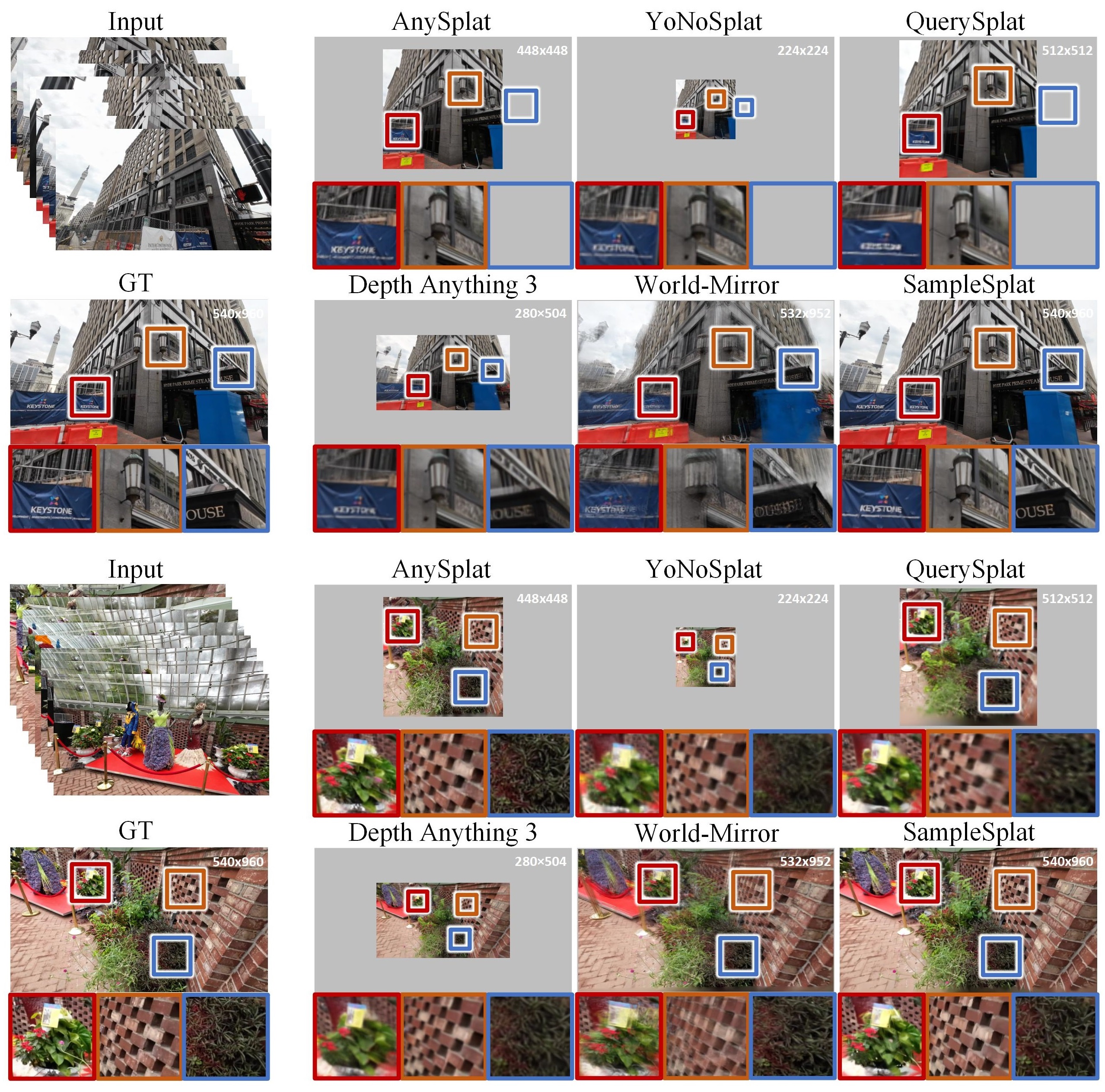}
    \caption{\textbf{Qualitative comparison of novel-view synthesis on DL3DV with 8 context views.} SampleSplat preserves fine textures, reduces ghosting, and maintains sharp object boundaries while preserving the original input resolution.}
    \label{fig:nvs_vis_02}
\end{figure}

Figures~\ref{fig:nvs_vis_01} and~\ref{fig:nvs_vis_02} present additional qualitative comparisons of novel-view synthesis on the DL3DV test set with two and eight context views, respectively. SampleSplat preserves fine textures, reduces ghosting, and maintains sharp object boundaries across both input settings.

\subsection{Analysis of Scene-Aware Sampling}
\label{app:sampling_visualization}

\begin{figure}[!ht]
    \centering
    \includegraphics[width=\linewidth,height=0.52\textheight,keepaspectratio]{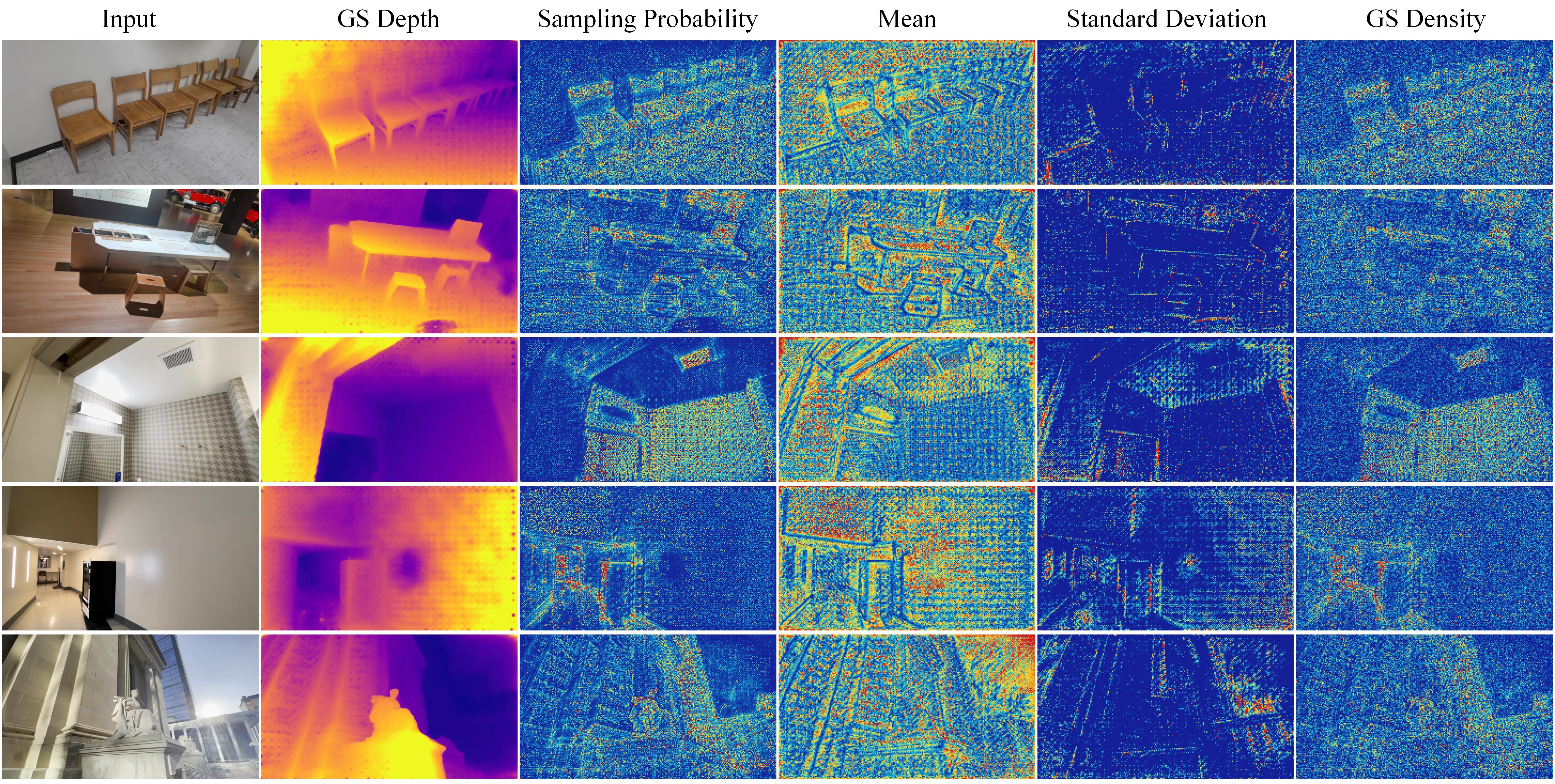}
    \caption{\textbf{Additional visualization of scene-aware sampling in SampleSplat.}  GS Density illustrates \textbf{adaptive Gaussian allocation according to local scene complexity}, with more Gaussians near boundaries and complex textures and fewer in flat regions.}
    \label{fig:noise_vis_01}
\end{figure}

To complement the rendering comparisons, Figure~\ref{fig:noise_vis_01} examines SampleSplat's learned spatial sampling. GS Depth guides Gaussian placement, while Sampling Probability favors regions with pronounced geometric or appearance variations. The offset mean and standard deviation control sample locations and dispersion, and GS Density reflects the resulting allocation.

In the second row, SampleSplat concentrates sampling around the boundaries of tables and chairs, allocating Gaussians more finely along these contours. This spatially focused allocation helps represent object boundaries where geometry and appearance change abruptly.

SampleSplat also responds to lighting variations on otherwise smooth surfaces. In the third and fourth rows, reflective regions on smooth walls attract sampling attention despite their limited geometric complexity. These examples suggest that the learned distribution responds to appearance variations as well as geometric boundaries, directing Gaussians toward regions with changing illumination and reflections. Despite stochastic fluctuations and uniform mixing, the visualizations illustrate how \textbf{SampleSplat adapts Gaussian allocation and spatial sampling distributions to local geometric and appearance complexity}.

\subsection{Input Field of View and Preprocessing}
\label{app:rebuttal_fov}

The main comparisons use each method's default input configuration. Where the required aspect ratio differs from the original, we take the largest centered crop with the required aspect ratio before resizing. For example, QuerySplat's default pipeline crops a $540\times960$ image to $540\times540$ and resizes it to $512\times512$. This preserves the largest field of view compatible with the required aspect ratio without stretching.

As shown in Table~\ref{tab:appendix_fov_config}, we evaluate SampleSplat and QuerySplat with full-field and center-cropped inputs under the same target-pose protocol. For the full-field comparison, we also evaluate QuerySplat with images stretched to $512\times512$ and render at the original $540\times960$ evaluation resolution. For the centered comparison, both methods use matching crops and a $512\times512$ evaluation resolution. As shown in Table~\ref{tab:appendix_matched_fov}, SampleSplat improves all four metrics over QuerySplat for both fields of view at every evaluated view count. The main tables use QuerySplat's strongest tested setting and SampleSplat's full-field setting, which preserves the original scene coverage and illustrates its support for different resolutions and aspect ratios.

\begin{table}[!t]
\centering
\caption{Input preprocessing and evaluation configurations for the field-of-view comparison. $^*$ denotes the configurations used in the main comparisons.}
\label{tab:appendix_fov_config}
\small
\setlength{\tabcolsep}{4pt}
\resizebox{\linewidth}{!}{\begin{tabular}{@{}llccc@{}}
\toprule
Method & Preprocessing & Input FOV & Input resolution & Eval. resolution \\
\midrule
QuerySplat -- Stretch & Stretch & Full & $512\times512$ & $540\times960$ \\
QuerySplat -- Center Crop$^{*}$ & Center crop to $540\times540$, then resize & Center & $512\times512$ & $512\times512$ \\
SampleSplat -- Full$^{*}$ & Original & Full & $540\times960$ & $540\times960$ \\
SampleSplat -- Center Crop & Center crop to $540\times540$, then resize & Center & $512\times512$ & $512\times512$ \\
\bottomrule
\end{tabular}}
\end{table}
\begin{table}[!t]
\centering
\caption{Reconstruction results under matched input fields of view and a shared target-pose protocol. $^*$ denotes the configurations used in the main comparisons.}
\label{tab:appendix_matched_fov}
\small
\setlength{\tabcolsep}{2.2pt}
\resizebox{\linewidth}{!}{%
\begin{tabular}{@{}l*{15}{c}@{}}
\toprule
Method & \multicolumn{5}{c}{2 views} & \multicolumn{5}{c}{6 views} & \multicolumn{5}{c}{8 views} \\
\cmidrule(lr){2-6}\cmidrule(lr){7-11}\cmidrule(lr){12-16}
& PSNR $\uparrow$ & SSIM $\uparrow$ & LPIPS $\downarrow$ & DISTS $\downarrow$ & \#GS & PSNR $\uparrow$ & SSIM $\uparrow$ & LPIPS $\downarrow$ & DISTS $\downarrow$ & \#GS & PSNR $\uparrow$ & SSIM $\uparrow$ & LPIPS $\downarrow$ & DISTS $\downarrow$ & \#GS \\
\midrule
QuerySplat -- Stretch
    & 20.9220 & 0.6293 & 0.3985 & 0.2016 & 524288
    & 18.3019 & 0.5553 & 0.5054 & 0.3032 & 524288
    & 18.7245 & 0.5657 & 0.4979 & 0.3000 & 524288 \\
QuerySplat -- Center Crop$^{*}$
    & 24.9523 & 0.7625 & 0.2803 & 0.1604 & 524288
    & 22.5033 & 0.6871 & 0.3606 & 0.2036 & 524288
    & 22.7817 & 0.6950 & 0.3568 & 0.2018 & 524288 \\
SampleSplat -- Full$^{*}$
    & 25.0869 & 0.7813 & 0.2566 & 0.1018 & 113400
    & 22.7937 & 0.7100 & 0.3022 & 0.1115 & 258552
    & 23.2350 & 0.7216 & 0.2881 & 0.1049 & 324000 \\
SampleSplat -- Center Crop
    & 26.3409 & 0.8282 & 0.2281 & 0.1102 & 57344
    & 23.5970 & 0.7480 & 0.2699 & 0.1176 & 130744
    & 24.0371 & 0.7581 & 0.2543 & 0.1097 & 163840 \\
\bottomrule
\end{tabular}%
}
\end{table}

\subsection{Sensitivity to Sampling Hyperparameters}
\label{app:rebuttal_sensitivity}

We assess sensitivity to $\beta$ and $\eta$ by training all configurations for 4K steps from the same initialization. As shown in Table~\ref{tab:appendix_sampling_sensitivity}, all four quality metrics vary little across the tested settings for both two and six input views.

\begin{table}[!t]
\centering
\caption{Sensitivity to $\beta$ and $\eta$ after 4K training steps from a shared initialization. $^*$ marks the recommended settings used in the main experiments.}
\label{tab:appendix_sampling_sensitivity}
\resizebox{\textwidth}{!}{%
\begin{tabular}{cc*{8}{c}}
\toprule
 &  & \multicolumn{4}{c}{2 Views} & \multicolumn{4}{c}{6 Views} \\
\cmidrule(lr){3-6}\cmidrule(lr){7-10}
$\beta$ & $\eta$ & PSNR $\uparrow$ & SSIM $\uparrow$ & LPIPS $\downarrow$ & DISTS $\downarrow$ & PSNR $\uparrow$ & SSIM $\uparrow$ & LPIPS $\downarrow$ & DISTS $\downarrow$ \\
\midrule
0.1* & 0.1* & 25.0291 & 0.7797 & 0.2564 & 0.1014 & 22.7428 & 0.7077 & 0.3035 & 0.1128 \\
0.5 & 0.1 & 24.9713 & 0.7787 & 0.2574 & 0.1024 & 22.7115 & 0.7069 & 0.3041 & 0.1129 \\
0.1 & 0.5 & 24.9854 & 0.7791 & 0.2556 & 0.1016 & 22.7361 & 0.7074 & 0.3037 & 0.1131 \\
0.2 & 0.2 & 24.9986 & 0.7795 & 0.2559 & 0.1014 & 22.7251 & 0.7073 & 0.3034 & 0.1127 \\
0.5 & 0.2 & 24.9866 & 0.7792 & 0.2567 & 0.1020 & 22.7240 & 0.7071 & 0.3038 & 0.1126 \\
0.5 & 0.5 & 24.9954 & 0.7792 & 0.2559 & 0.1018 & 22.7305 & 0.7073 & 0.3037 & 0.1130 \\
\bottomrule
\end{tabular}%
}
\end{table}

\subsection{Learned Allocation at Matched Gaussian Budgets}
\label{app:rebuttal_allocation}

We compare learned anchor allocation ($\eta=0.1$) with uniform selection ($\eta=1$) at $540\times960$, holding the learned offset distributions and the Gaussian budget fixed within each pair. As shown in Table~\ref{tab:appendix_allocation_budgets}, learned allocation improves all four metrics at every tested budget for both two and six input views. From the default to the lowest tested budget, the PSNR gain increases from 0.3270 to 0.5599~dB for two views and from 0.2783 to 0.7823~dB for six views.

\begin{table}[!t]
\centering
\caption{Learned versus uniform anchor allocation across Gaussian budgets. $^*$ indicates a default setting used in the main experiments.}
\label{tab:appendix_allocation_budgets}
\resizebox{\textwidth}{!}{%
\begin{tabular}{c*{12}{c}}
\toprule
 & \multicolumn{6}{c}{2 Views} & \multicolumn{6}{c}{6 Views} \\
\cmidrule(lr){2-7}\cmidrule(lr){8-13}
$\eta$ & $\rho(N)$ & PSNR $\uparrow$ & SSIM $\uparrow$ & LPIPS $\downarrow$ & DISTS $\downarrow$ & \#GS & $\rho(N)$ & PSNR $\uparrow$ & SSIM $\uparrow$ & LPIPS $\downarrow$ & DISTS $\downarrow$ & \#GS \\
\midrule
1 & 0.75 & 22.7712 & 0.7210 & 0.3271 & 0.1444 & 48600 & 0.5 & 20.4350 & 0.6465 & 0.3810 & 0.1677 & 97200 \\
0.1* & 0.75 & 23.3311 & 0.7303 & 0.3203 & 0.1319 & 48600 & 0.5 & 21.2173 & 0.6582 & 0.3685 & 0.1518 & 97200 \\
1 & 1 & 23.8618 & 0.7482 & 0.2971 & 0.1263 & 64800 & 0.75 & 21.8586 & 0.6840 & 0.3429 & 0.1420 & 145800 \\
0.1* & 1 & 24.4278 & 0.7616 & 0.2821 & 0.1117 & 64800 & 0.75 & 22.3525 & 0.6942 & 0.3239 & 0.1241 & 145800 \\
1 & 1.25 & 24.3851 & 0.7610 & 0.2826 & 0.1175 & 81000 & 1 & 22.3481 & 0.6969 & 0.3286 & 0.1321 & 194400 \\ 
0.1* & 1.25 & 24.8630 & 0.7741 & 0.2651 & 0.1045 & 81000 & 1 & 22.6913 & 0.7057 & 0.3079 & 0.1150 & 194400 \\
1 & 1.33 & 24.4888 & 0.7634 & 0.2799 & 0.1157 & 86184 & 1.25 & 22.5001 & 0.7012 & 0.3239 & 0.1282 & 243000 \\
0.1* & 1.33 & 24.9363 & 0.7763 & 0.2623 & 0.1035 & 86184 & 1.25 & 22.7824 & 0.7094 & 0.3029 & 0.1120 & 243000 \\
1 & 1.5 & 24.6395 & 0.7672 & 0.2759 & 0.1133 & 97200 & 1.33 & 22.5154 & 0.7017 & 0.3235 & 0.1276 & 258552 \\
0.1* & 1.5 & 25.0313 & 0.7793 & 0.2587 & 0.1024 & 97200 & 1.33* & 22.7937 & 0.7100 & 0.3022 & 0.1115 & 258552 \\
1 & 1.75 & 24.7599 & 0.7701 & 0.2731 & 0.1111 & 113400 & 1.5 & 22.5149 & 0.7019 & 0.3235 & 0.1270 & 291600 \\
0.1* & 1.75* & 25.0869 & 0.7813 & 0.2566 & 0.1018 & 113400 & 1.5 & 22.7872 & 0.7103 & 0.3018 & 0.1111 & 291600 \\
\bottomrule
\end{tabular}%
}
\end{table}

\begin{table}[!t]
\centering
\caption{Gradient estimator comparison after approximately 3K training steps. $^*$ marks the estimator used by SampleSplat.}
\label{tab:appendix_gradient_estimators}
\resizebox{\textwidth}{!}{%
\begin{tabular}{lc*{8}{c}}
\toprule
 &  & \multicolumn{4}{c}{2 Views} & \multicolumn{4}{c}{6 Views} \\
\cmidrule(lr){3-6}\cmidrule(lr){7-10}
Method & s/step & PSNR $\uparrow$ & SSIM $\uparrow$ & LPIPS $\downarrow$ & DISTS $\downarrow$ & PSNR $\uparrow$ & SSIM $\uparrow$ & LPIPS $\downarrow$ & DISTS $\downarrow$ \\
\midrule
\textbf{Opacity surrogate*} & \textbf{2.79} & \textbf{24.96304} & \textbf{0.778086} & \textbf{0.257631} & \textbf{0.102080} & \textbf{22.71881} & \textbf{0.706817} & \textbf{0.304006} & \textbf{0.113412} \\
Gumbel-ST & 8.40 & 23.81262 & 0.749849 & 0.279834 & 0.108337 & 22.05069 & 0.681622 & 0.328773 & 0.125416 \\
REINFORCE & 2.86 & 24.57744 & 0.762454 & 0.275680 & 0.111095 & 22.51206 & 0.696464 & 0.317809 & 0.122479 \\
\bottomrule
\end{tabular}%
}
\end{table}

\subsection{Opacity Surrogate and Alternative Gradient Estimators}
\label{app:rebuttal_estimators}

The opacity-based surrogate provides a biased gradient and does not directly estimate the marginal benefit of adding a Gaussian. Although an unsampled anchor does not contribute to rendering in the current step, its logit can still receive an indirect gradient through softmax normalization. Related approaches use the opacity path to learn discrete pruning decisions. Compact-3DGS~\citep{lee2024compact} uses a straight-through estimator for a binary retention mask, and LP-3DGS~\citep{zhang2024lp} learns a pruning mask that gates Gaussian opacity.

Our sampler allocates a count to each anchor under a fixed total budget. When the budget $M$ exceeds the number of anchors, some anchors must contribute multiple Gaussians, whereas plain top-$k$ selection can pick each anchor only once. We compare with Gumbel-ST and REINFORCE implementations that support sampling with replacement and count allocation, using the same candidate anchors, budgets, and initialization for approximately 3K training steps. As shown in Table~\ref{tab:appendix_gradient_estimators}, the opacity surrogate outperforms both estimators on all four metrics at both view counts. Its training time per step is about one-third of Gumbel-ST's and comparable to REINFORCE's. Together with the budget-matched allocation results, these comparisons support the practical effectiveness of the surrogate, especially at low budgets.

\end{document}